\documentclass{article}
\PassOptionsToPackage{noend}{algorithmic}
\usepackage[preprint]{icml2027}

\usepackage{amsmath,amsfonts,bm}

\def\eqref#1{equation~\ref{#1}}

\def\1{\bm{1}}

\DeclareMathAlphabet{\mathsfit}{\encodingdefault}{\sfdefault}{m}{sl}
\SetMathAlphabet{\mathsfit}{bold}{\encodingdefault}{\sfdefault}{bx}{n}

\newcommand{\KL}{D_{\mathrm{KL}}}

\usepackage{amsmath,amssymb,mathtools,amsthm}
\usepackage{booktabs}
\usepackage{graphicx}
\usepackage{placeins}
\usepackage{microtype}
\usepackage{enumitem}
\usepackage{hyperref}
\hypersetup{hidelinks}
\usepackage{xurl}
\usepackage{tikz}
\usetikzlibrary{positioning,arrows.meta}
\usepackage{xcolor}
\newcommand{\sg}{\operatorname{sg}}

\newcommand{\muref}{\mu_{\mathrm{ref}}}
\newcommand{\Pref}{\mathbb{P}_{\mathrm{ref}}}

\newcommand{\Pstars}{\mathbb{P}_{Q,s}^{\star}}

\newcommand{\Vsoft}{\mathcal{V}_{\beta,\mathrm{ref}}}

\newcommand{\Rdens}{\mathcal{R}}

\newtheorem{proposition}{Proposition}
\newtheorem{theorem}{Theorem}

\newtheorem{corollary}{Corollary}
\theoremstyle{remark}

\setlist{nosep,leftmargin=1.5em}

\icmltitlerunning{Reinforcement Learning by Change of Measure}
\begin{document}
\twocolumn[
\icmltitle{Reinforcement Learning by Change of Measure: A BSDE Theory for Generative Policies}
\begin{icmlauthorlist}
\icmlauthor{Zihao Wang}{utc}
\end{icmlauthorlist}
\icmlaffiliation{utc}{Department of Computer Science and Engineering, University of Tennessee at Chattanooga, Chattanooga, Tennessee, USA}
\icmlcorrespondingauthor{Zihao Wang}{zihao-wang@utc.edu}
\vskip 0.3in
]
\printAffiliationsAndNotice{}
\begin{abstract}
Online reinforcement learning with generative policies requires translating scalar critic values into changes in the multi-step stochastic dynamics that generate actions.
Existing online generative-policy methods typically focus on actor-side objectives based on value reweighting, importance sampling, or critic action gradients. We seek a unified formulation that also identifies the soft continuation value used in the Bellman update.
We introduce a BSDE-based actor--critic formulation for online RL with generative policies. An offline generative policy defines a fixed reference process, and critic-induced improvement is recast as a controlled change of its path law toward the desired Gibbs endpoint distribution.
Under the reference law, the Gibbs endpoint tilt defines a positive martingale whose logarithm satisfies a quadratic backward stochastic differential equation (QBSDE). This QBSDE couples the soft Bellman continuation with the actor's Doob--Girsanov drift correction.
This equivalence converts Boltzmann policy improvement into a QBSDE estimation problem under the reference process. Building on this principle, we develop Value-Only BSDE-Controlled Diffusion Policies (VBCDP), which learns the value and policy drift directly from scalar critic evaluations without requiring critic action gradients. Controlled experiments recover analytic Gibbs--Doob solutions, while results on six DeepMind Control Suite tasks show consistent improvement over matched frozen references, with mean gains of $13.5\%$-$63.2\%$, and competitive performance against modern generative-policy baselines.
\end{abstract}

\section{Introduction}
\label{sec:introduction}

An offline diffusion policy has already solved one difficult problem: it has
learned where plausible actions lie. Online reinforcement learning (RL)
introduces
a different object, a critic $Q(s,a)$ that assigns a scalar value to a completed
action. These two objects do not naturally speak the same language.  The policy
changes a noise variable through many stochastic steps, whereas the critic
returns one number at the endpoint. The central question of this paper is
therefore:
\vspace{-5pt}
\begin{quote}
\emph{How can scalar critic evaluations determine both the drift of an improved
diffusion policy and the continuation value in the Bellman update?}
\end{quote}
\vspace{-5pt}

Existing methods answer this question through different actor-side
constructions. QVPO, DPMD/SDAC, and MaxEntDP form $Q$-weighted variational,
score, or noise-prediction objectives
\citep{ding2024qvpo,ma2025efficient,dong2025maxentdp}; QSM relates the policy
score to $\nabla_a Q$, DQS treats $-Q$ as the energy of a diffusion sampler,
and DIME optimizes a variational lower bound on the maximum-entropy objective
\citep{psenka2024qsm,jain2025dqs,celik2025dime}. RFM further unifies noise- and
gradient-expectation targets as posterior-mean estimators
\citep{li2026reverse}. These methods provide principled ways to fit or sample
a $Q$-preferred actor
. Our focus is to jointly identify the actor drift and the Bellman continuation value through a single path-space density martingale. We seek a single stochastic object from which both can be recovered. This shifts attention
from how to estimate a local actor target to the probability-law
transformation that policy improvement should realize.

At a given state $s$, the offline diffusion provides a reference action law
$\muref(\cdot\mid s)$, while a fixed critic $Q(s,a)$ scores candidate actions.
We use this law explicitly as the base measure for policy improvement, with
temperature $\beta>0$ controlling the critic-induced reweighting. The resulting desired endpoint law is the critic-induced Gibbs tilt
\begin{equation}
  \pi_Q^\star(a\mid s)
  \propto
  \muref(a\mid s)e^{Q(s,a)/\beta}.
  \label{eq:intro-gibbs}
\end{equation}
This policy is equivalently the unique solution of
$\max_{\pi\ll\muref}\{\mathbb E_{A\sim\pi}[Q(s,A)]
-\beta\KL(\pi\|\muref)\}$
\citep{peters2010reps,geist2019regularized}.
This variational form makes the division of roles explicit: the reference
policy supplies the base distribution of plausible actions, while the critic
redistributes probability mass according to their values. More importantly,
Eq.~\ref{eq:intro-gibbs} already specifies the desired endpoint law; what
remains is to realize this reweighting through the stochastic dynamics of the
reference diffusion. Boltzmann policy improvement is therefore recast from
direct target-distribution construction as a terminal-law control problem on
a process that we already know how to simulate.

\begin{figure*}[t]
\centering
\usetikzlibrary{arrows.meta,calc}

\begin{tikzpicture}[
    x=1cm,
    y=0.8cm,
    font=\small,
    map/.style={
        <->,
        >=Latex,
        line width=1.0pt,
        shorten >=4pt,
        shorten <=4pt
    },
    lbl/.style={
        inner sep=2pt,
        outer sep=1pt,
        align=center
    }
]

\node[lbl] (G) at (-4.0,2.3) {
    \textbf{\color{olive}RL target: Gibbs endpoint tilt}\\[2pt]
    $\displaystyle
    \pi_Q^\star(a\mid s)
    \propto
    \mu_{\rm ref}(a\mid s)
    e^{Q(s,a)/\beta}$
};

\node[lbl] (M) at (4.0,2.3) {
    \textbf{\color{violet} Positive martingale}\\[2pt]
    $\displaystyle
    M_t=
    \mathbb E_{\rm ref}
    \!\left[
    e^{Q(s,A_T)/\beta}
    \mid\mathcal F_t
    \right]$
};

\node[lbl] (B) at (4.0,-1.0) {
    \textbf{\color{blue} Log-martingale QBSDE}\\[2pt]
    $\displaystyle
    dY_t=
    -\frac12\|Z_t\|^2dt
    +Z_t^\top dW_t,$\\[-1pt]
    $\displaystyle
    Y_T={Q(s,A_T)}/{\beta}$
};

\node[lbl] (D) at (-4.0,-1.0) {
    \textbf{\color{orange} Doob--Girsanov control}\\[2pt]
    $\displaystyle
    dX_t=
    \sigma\bigl(z_{\rm ref}+Z_t\bigr)dt
    +\sigma\,dW_t^\star$
};

\node[lbl] (C) at (0,0.65) {
$\displaystyle
\begin{aligned}
\beta Y_0
&=
\beta\log
\mathbb E_{\rm ref}\!\left[
 e^{Q(s,A_T)/\beta}
\right] \\[-1pt]
&=V_{\beta,\rm ref}[Q](s),
\qquad
u_t^\star=Z_t .
\end{aligned}$
};

\draw[map]
    (G) -- node[above] {path-space lift} (M);

\draw[map]
    (M) -- node[right, align=center] {$Y_t=\log M_t$\\It\^o} (B);

\draw[map]
    (B) -- node[below] {Girsanov} (D);

\draw[map]
    (D) -- node[left, align=center] {induced\\terminal law} (G);

\end{tikzpicture}
\vspace{-3mm}
\caption{
Our new viewpoint for generative policy: A reference-relative Gibbs endpoint tilt is
lifted to the reference path space. The positive conditional-exponential
martingale propagates the terminal likelihood ratio backward in time; its
logarithm yields a quadratic BSDE; and the same martingale integrand $Z_t$ is
the Doob--Girsanov drift correction that realizes the improved endpoint law.
Consequently, $\beta Y_0$ and $Z_t$ are the value and control components of the same change of measure.
}
\label{fig:method-overview}
\vspace{-6mm}
\end{figure*}
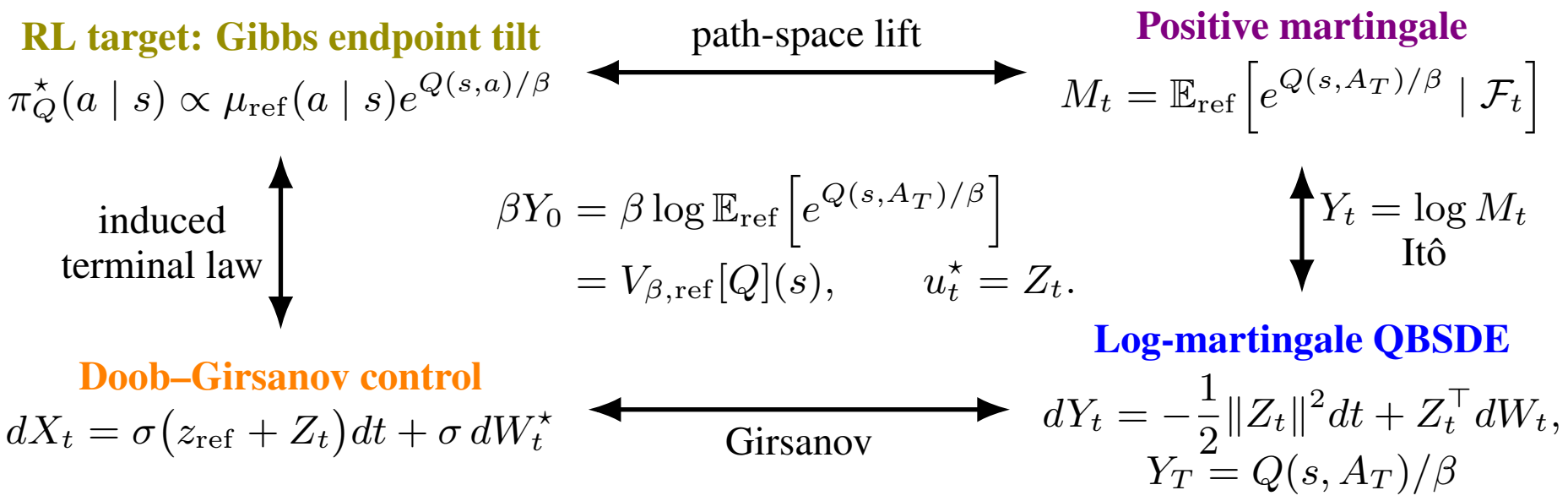

Figure~\ref{fig:method-overview} shows how this terminal-law control problem
becomes tractable. Because the Gibbs target differs from the reference only
through an endpoint likelihood ratio, propagating this ratio backward along
the reference process naturally produces a positive density martingale.
Taking its logarithm yields a QBSDE, whose martingale integrand $Z_t$ is,
by Girsanov's theorem, exactly the drift correction that realizes the desired
endpoint law. Thus the same probabilistic object both propagates the Gibbs
reweighting backward and determines how the generative dynamics must change,
reducing Boltzmann policy improvement to QBSDE estimation under the reference
process.

Building on change-of-measure identities
\citep{doob1957conditional,girsanov1960transforming,boue1998variational},
we use the representation in Figure~\ref{fig:method-overview} to construct a
fixed-reference online actor--critic. The soft value \mbox{$\beta Y_0$} supplies
Bellman continuation, while \mbox{$Z_t$} provides the actor's drift correction.
We learn the two components through Monte Carlo log-moment fitting and a centered
terminal-residual objective, using only scalar critic evaluations.

We introduce a \textit{new BSDE-based framework for online reinforcement learning with generative diffusion policies}, jointly learning the actor drift and soft Bellman continuation through a single quadratic BSDE:
\textbf{First,} 
we formulate online generative-policy improvement through a single change of measure: a Gibbs
endpoint tilt induces a positive martingale whose logarithm satisfies a QBSDE, so that the soft continuation $\beta Y_0$ and actor drift $Z_t$
arise from one path-space transformation.
\textbf{Second,} we establish the
endpoint--path--QBSDE--control equivalence, prove exact Gibbs--Doob for Reinforcement Learning Diffusion policy
identification by the terminal-residual objective, and develop a decoupled
value-only solver under the simulable reference law.
\textbf{Third,} controlled experiments recover closed-form and
non-Gaussian Gibbs--Doob targets, while online experiments show consistent
improvement over every matched frozen reference and competitive performance
against modern generative-policy baselines, with zero critic
action-gradient evaluations.

\section{Method}
\subsection{Problem Setting}
\label{sec:reference}

Consider a discounted Markov decision process
$\mathcal{M}=(\mathcal{S},\mathcal{A},P,r,\gamma)$ with continuous bounded
actions, rescaled coordinatewise to $\mathcal{A}=[-1,1]^d$. Let
$\mathcal{D}_0$ be a fixed offline dataset generated by a behavior policy,
and fix a state-conditional reference kernel $\muref(\cdot\mid s)$ derived
from $\mathcal{D}_0$. Online interaction produces a growing replay dataset
$\mathcal{D}_{\mathrm{on}}$ for value estimation, while $\muref$ remains
fixed throughout policy improvement. Candidate policies are compared with,
and restricted to be absolutely continuous with respect to, this offline
reference.

\textbf{Path-space reference.}
We assume that $\muref$ is realized as the terminal action law of the forward
controlled diffusion
\begin{equation}
\begin{gathered}
dX_t
  =\sigma z_{\mathrm{ref}}(t,X_t;s)\,dt+\sigma\,dW_t,
  \\
X_0=0,\qquad A_T=\tanh X_T,
\end{gathered}
\label{eq:reference-sde}
\end{equation}
where $\sigma>0$, $W$ is a $d$-dimensional Brownian motion, and
$z_{\mathrm{ref}}$ is a fixed critic-independent control for which the SDE is
well posed. For each state $s$, let $\Pref^s$ denote the induced path law and
define
\begin{equation}
  \muref(B\mid s)
  \coloneqq
  \Pref^s\!\left(\tanh X_T\in B\right),
  \qquad B\in\mathcal{B}(\mathcal{A}).
  \label{eq:reference-endpoint-law}
\end{equation}
Thus the same offline policy supplies both the endpoint reference measure and
the path measure relative to which VBCDP performs online improvement. The
experimental instantiation of $z_{\mathrm{ref}}$ is summarized in
Section~\ref{sec:experiment-protocol}; its construction is deferred to
Appendix~\ref{app:reference-construction}.

\textbf{Scalar terminal labels.}
We maintain a critic $Q_\psi(s,a)$ and a slowly moving target critic
$Q_{\psi^-}$. During one policy-improvement solve, $Q_{\psi^-}$ and
$z_{\mathrm{ref}}$ are fixed. The critic enters through the dimensionless
terminal label
\begin{equation}
  G_s(X_T)
  \coloneqq
  {Q_{\psi^-}(s,\tanh X_T)}/{\beta}
  \label{eq:terminal-energy}
\end{equation}

\subsection{From Endpoint Values to Diffusion Drifts}
\label{sec:gibbs-endpoint}

With the reference process and terminal label now fixed, policy improvement
separates into two questions: which endpoint law should replace
$\muref(\cdot\mid s)$, and which change in drift realizes that law? The first
question has an exact variational answer. For each fixed state and critic,
consider
\begin{equation}
\begin{gathered}
\mathcal{J}_Q(\pi;\muref)
  \coloneqq
  \mathbb{E}_{A\sim\pi(\cdot\mid s)}[Q(s,A)]
  \\
{}-\beta\KL\!\left(
    \pi(\cdot\mid s)\|
    \muref(\cdot\mid s)
  \right).
\end{gathered}
\label{eq:reference-improvement-objective}
\end{equation}
Its unique optimizer is the reference-relative Gibbs law
\begin{equation}
\begin{gathered}
\frac{d\pi_Q^\star(\cdot\mid s)}
       {d\muref(\cdot\mid s)}(a)
  =
  \exp\!\left(
    \frac{Q(s,a)-\Vsoft[Q](s)}{\beta}
  \right),
  \\
  \Vsoft[Q](s)
  =
  \beta\log
  \mathbb{E}_{A\sim\muref(\cdot\mid s)}
  \!\left[e^{Q(s,A)/\beta}\right].
\end{gathered}
\label{eq:gibbs-policy-main}
\end{equation}
Thus the reference supplies the base density and concentration of plausible actions, while the critic redistributes mass relative to it.
Equation~\ref{eq:gibbs-policy-main} settles the endpoint question. We now
address the dynamical one: how to lift this terminal reweighting to the
reference path law and recover the drift correction that realizes it.

\subsubsection{Lifting the Gibbs Tilt to Path Space}
\label{sec:bsde-equivalence}

Equation~(\ref{eq:gibbs-policy-main}) determines the desired endpoint
law, but it appears to say nothing about the diffusion dynamics that
generate it. The key observation is that the missing drift is already
encoded in the density of the Gibbs tilt.

Let $G_s\coloneqq Q(s,A_T)/\beta$ and
$Y_0(s)\coloneqq
\log\mathbb E_{\mathrm{ref}}\!\left[e^{G_s}\right]$.
The {\color{violet} positive martingale} in
Fig.~\ref{fig:method-overview} is
${\color{violet}
M_t\coloneqq
\mathbb E_{\mathrm{ref}}
[e^{G_s}\mid\mathcal F_t]}$,
with $M_0=e^{Y_0(s)}$. We lift the endpoint Gibbs tilt to path space by
normalizing its terminal value:
\begin{equation}
  L_T
  \coloneqq
  \frac{d\Pstars}{d\Pref^s}
  =
  \frac{M_T}{M_0}
  =
  e^{G_s-Y_0(s)}.
  \label{eq:terminal-density-process}
\end{equation}

We recover the time-dependent control field by following this density backward:
$L_t\coloneqq M_t/M_0
=\mathbb E_{\mathrm{ref}}[L_T\mid\mathcal F_t]$.
Since $M_t$---and hence $L_t$---is a positive Brownian martingale, its
multiplicative representation is
$dM_t=M_tZ_t^\top dW_t$, equivalently
$dL_t=L_tZ_t^\top dW_t$, for predictable process $Z_t$.

Taking the logarithm of $M_t$, define $Y_t
  \coloneqq
  Y_0(s)+\log L_t
  =
  \log\mathbb E_{\mathrm{ref}}
  \left[e^{G_s}\mid\mathcal F_t\right]$. It\^o's formula immediately yields a very elegant {\color{blue} quadratic BSDE form} (marked in blue of Fig. \ref{fig:method-overview}):
\begin{equation}
  dY_t
  =
  -\frac12\|Z_t\|_2^2dt
  +Z_t^\top dW_t,
  \qquad
  Y_T=G_s.
  \label{eq:bsde}
\end{equation} (The proof relies on the Brownian martingale representation theorem and Girsanov's theorem; see Appendix~\ref{app:gibbs-bsde} for details.)
The quadratic generator is the It\^o correction obtained by taking the logarithm of the Gibbs density martingale.

The same martingale also determines the actor. Indeed,
\begin{equation}
  L_T
  =
  \exp\left(
    \int_0^T Z_t^\top dW_t
    -\frac12\int_0^T\|Z_t\|_2^2dt
  \right).
  \label{eq:stochastic-exponential-density}
\end{equation}
Girsanov's theorem therefore turns $W_t^\star = W_t-\int_0^tZ_\tau d\tau$
into Brownian motion under $\Pstars$, and the reference process is a {\color{orange} Doob--Girsanov SDE} shown in Fig. \ref{fig:method-overview}:
\begin{equation}
  dX_t
  =
  \sigma\bigl(
    z_{\mathrm{ref}}(t,X_t;s)+Z_t
  \bigr)dt
  +\sigma dW_t^\star.
  \label{eq:doob-controlled-sde-main}
\end{equation}

The same $Z_t$ therefore appears twice without separate construction:
under $\Pref^s$, it is the martingale integrand of the Gibbs density;
under $\Pstars$, it is the drift correction of the improved diffusion.
This closes the cycle in Fig.~\ref{fig:method-overview}: the endpoint Gibbs
tilt determines the positive martingale $M_t$ and density process $L_t$;
$Y_t=\log M_t$ yields the quadratic BSDE; its integrand $Z_t$ yields the
Doob--Girsanov drift; and the resulting controlled diffusion recovers the
same Gibbs endpoint law. The four objects in Fig.~\ref{fig:method-overview}
are therefore equivalent representations of one reference-relative policy
improvement.

Operationally, this equivalence replaces direct sampling from the generally
intractable target law $\Pstars$ with a BSDE solved along trajectories from
the simulable reference law $\Pref^s$. The solution returns both its
normalizing value $Y_0$ and the realizing drift $Z_t$. We now formalize this
closed loop as the central scalar-to-drift theorem.

\begin{theorem}[\textit{Central theorem:} Joint value–drift representation]
\label{thm:scalar-to-drift}
Fix a state $s$, the reference path law $\Pref^s$, and a bounded measurable
action value $Q(s,\cdot)$. Then:
\textbf{(i)} The reference-relative objective
$\mathcal J_Q(\pi;\muref)$ has the unique optimizer
$\pi_Q^\star$ given by Eq.~(\ref{eq:gibbs-policy-main}).
\textbf{(ii)} The path-space lift in
Eq.~(\ref{eq:terminal-density-process}) has endpoint law
$\pi_Q^\star$ and attains the same optimum:
\begin{equation}
\Vsoft[Q](s)
=
\sup_{\mathbb P\ll\Pref^s}
\left\{
\mathbb E_{\mathbb P}Q(s,A_T)
-\beta\KL(\mathbb P\|\Pref^s)
\right\}.
\label{eq:path-variational-main}
\end{equation}
\textbf{(iii)} The associated positive martingale yields the quadratic
BSDE in Eq.~(\ref{eq:bsde}), whose solution jointly identifies
the soft scalar $\Vsoft[Q](s)=\beta Y_0(s)$ and the drift correction
$Z_t$ realizing $\pi_Q^\star$ through the controlled diffusion in
Eq.~(\ref{eq:doob-controlled-sde-main}).

Thus the Bellman continuation value and the generative actor drift are not separately constructed targets: they are the scalar and martingale components of the same optimal path-space change of measure.
\end{theorem}

A full proof is given in
Appendix~\ref{app:gibbs-bsde}.
Under standard Markov regularity conditions, $Z_t$ admits the feedback
representation $Z_t=Z(t,X_t;s)$ used by the neural controller that defined in \ref{sec:learning}; see
Appendix~\ref{app:gibbs-bsde}.
The central theorem gives each object a distinct role. The endpoint identity specifies
\textbf{\emph{which}} policy is desired, the path-space identity quantifies the cost of
departing from the reference process, and the QBSDE determines \textbf{\emph{how}} that
change is realized: $\beta Y_0$ is the scalar soft value used by the critic,
whereas $Z_t$ is the vector-valued drift correction used by the actor.

The key consequence is computational: \textit{instead of solving directly for the
Gibbs-improved policy, we solve a BSDE under the reference process that we
already know how to simulate.}

\subsection{Solve the Quadratic BSDE}
\label{sec:learning}

Theorem~\ref{thm:scalar-to-drift} identifies two quantities required for
 policy improvement. The $Y_0$ is the log normalizer
of the Gibbs tilt, while the process $Z_t$ specifies the corresponding change
in diffusion drift.

\begin{corollary}[Value--control decoupling]
\label{cor:gauge-invariance}
Let $Q'(s,a)=Q(s,a)+b(s)$. Then
$Y_0^{Q'}(s)=Y_0^Q(s)+b(s)/\beta$, whereas
$\pi_{Q'}^\star(\cdot\mid s)=\pi_Q^\star(\cdot\mid s)$ and
$Z_t^{Q'}=Z_t^Q$ almost everywhere.
\end{corollary}

Corollary~\ref{cor:gauge-invariance}, proved in
Appendix~\ref{app:gibbs-bsde}, shows that adding a state-dependent offset
$b(s)$ to the critic shifts the log normalizer $Y_0$ by $b(s)/\beta$ while
leaving the actor control $Z_t$ unchanged. Thus $Y_0$ absorbs the state-only
normalization, whereas $Z_t$ depends only on the action-dependent
variation of $Q(s,\cdot)$. We therefore can estimate the two quantities separately
from the same frozen reference trajectories.

\textbf{Estimate the soft scalar value $\beta Y_0$.}
For each replay state $s_i$, draw $K$ trajectories from the fixed reference
process, write their terminal actions as $A_{i,k}$, and evaluate the frozen
target critic through: $g_{i,k}={Q_{\psi^-}(s_i,A_{i,k})}/{\beta}$.
Because $Y_0(s)=\log\mathbb E_{\mathrm{ref}}
[\exp(Q(s,A_T)/\beta)]$, the sample log-moment
$\widehat y_i=\log(K^{-1}\sum_{k=1}^K e^{g_{i,k}})$ directly supervises the
value network:
\begin{equation}
  \mathcal L_Y(\phi)
  =\frac1B\sum_{i=1}^B
  \left(V_\phi(s_i,\beta)-\widehat y_i\right)^2.
  \label{eq:value-anchor}
\end{equation}
Here $V_\phi$ estimates the dimensionless value $Y_0$; the reward-scale value
is $\beta V_\phi$. Implementation and approximation details are deferred to
Appendices~\ref{app:solver-implementation} and~\ref{app:approximations}.

\textbf{Learn the drift $Z_t$.}
Fix a state $s$ and let an admissible residual control $u$ induce the path law
$\mathbb P_u^s$. Relative to the same reference law, the desired Gibbs--Doob
change and the control-induced change are
\[
\begin{gathered}
  \log\frac{d\Pstars}{d\Pref^s}
  =\frac{Q(s,A_T)}{\beta}-Y_0(s),
  \\
  \log\frac{d\mathbb P_u^s}{d\Pref^s}
  =\int_0^T u_t^\top dW_t
   -\frac12\int_0^T\|u_t\|_2^2dt.
\end{gathered}
\]
The residual drift realizes the Gibbs tilt when these two changes agree, or
equivalently when
\begin{equation}
  Y_0(s)
  +\int_0^T u_t^\top dW_t
  -\frac12\int_0^T\|u_t\|_2^2dt
  =\frac{Q(s,A_T)}{\beta}.
  \label{eq:terminal-control-consistency}
\end{equation}

\begin{proposition}[Terminal residual as a path-density ratio]
\label{prop:density-ratio-residual}
Assume $Y_0$ is exact and the admissible laws
$\mathbb P_u^s$, $\Pstars$, and $\Pref^s$ are mutually absolutely continuous.
Define
\begin{equation}
  \Rdens_u
  \coloneqq
  Y_0(s)
  +\int_0^T u_t^\top dW_t
  -\frac12\int_0^T\|u_t\|_2^2dt
  -\frac{Q(s,A_T)}{\beta}.
  \label{eq:density-ratio-residual}
\end{equation}
Then, whenever the displayed quantities are integrable,
\begin{equation}
  \Rdens_u
  =\log\frac{d\mathbb P_u^s}{d\Pstars},
  \qquad
  \mathbb E_{\mathbb P_u^s}[\Rdens_u]
  =\KL(\mathbb P_u^s\|\Pstars).
  \label{eq:density-ratio-identity}
\end{equation}
\end{proposition}

\begin{corollary}[Exact terminal consistency]
\label{cor:exact-terminal-consistency}
Under the assumptions of Proposition~\ref{prop:density-ratio-residual},
$\Rdens_u=0$ almost surely if and only if
$\mathbb P_u^s=\Pstars$. When the Girsanov drift representation is unique, the
corresponding control satisfies $u_t=Z_t$ almost everywhere.
If $\Rdens_u$ is square-integrable under $\Pref^s$, the same identification holds when its variance is zero. This population statement does not guarantee identification from zero empirical variance on a finite path bank.
\end{corollary}

We parameterize the residual drift by
$u_\theta(t,x;s,\beta)=z_\theta(t,x;s,\beta)-z_{\mathrm{ref}}(t,x;s)$.
Let $S_{i,k,N}^{\theta}$ be the accumulated Euler BSDE increments along reference path $(i,k)$, initialized at zero. Define $r_{i,k}=S_{i,k,N}^{\theta}-g_{i,k}$ and $\bar r_i=K^{-1}\sum_k r_{i,k}$. We fit the control using the profiled loss
\begin{equation}
\begin{gathered}
\text{}\\[3pt]
\text{\mbox{$\displaystyle \mathcal L_Z(\theta)=\frac1{BK}\sum_{i=1}^B\sum_{k=1}^K(r_{i,k}-\bar r_i)^2.$}}
\end{gathered}
  \label{eq:control-bsde-loss}
\end{equation}
During this update, the reference paths and target critic remain fixed. The value network influences the actor through critic continuation and the resulting terminal labels; the actor loss does not backpropagate to the value or target-critic networks. The complete recursion and update schedule are
specified in Appendix~\ref{app:solver-implementation}.
Algorithm~\ref{alg:vbcdp-online} summarizes the online update sequence.
Equation~\ref{eq:value-anchor}
therefore identifies the Gibbs normalization, while
Eq.~\ref{eq:control-bsde-loss} fits the path-law change associated with that normalization.

\subsection{From QBSDE Solution to Policy Improvement}
\label{sec:actor-critic-closure}

The preceding sections construct and solve, for each state, the QBSDE induced
by a fixed critic and reference process. To obtain an online RL algorithm, its
learned value and control components close the actor--critic loop. The residual
control $u_\theta$, which estimates $Z_t$, changes the actor drift,
\begin{equation}
\begin{gathered}
dX_t
  =\sigma\bigl(z_{\mathrm{ref}}(t,X_t;s)
  +u_\theta(t,X_t;s,\beta)\bigr)dt+\sigma dW_t,
  \\
A_T=\tanh X_T,
\end{gathered}
\label{eq:controlled-policy}
\end{equation}
while the reward-scale estimate $\beta V_{\bar\phi}$ of $\beta Y_0$ supplies
the critic continuation target,
\begin{equation}
\begin{gathered}
y_Q=r+\gamma m\,\beta V_{\bar\phi}(s',\beta),
  \\
  \mathcal L_Q(\psi)
  =\mathbb E\!\left[
    \left(Q_\psi(s,a)-y_Q\right)^2
  \right],
\end{gathered}
\label{eq:critic-backup}
\end{equation}
where $m$ is the nonterminal mask. Thus the actor and critic receive the
control and value components of the same reference-relative change of measure.
This statewise construction must also define a coherent update across the MDP.
At population level, $\beta Y_0(s)=\mathcal S_{\mathrm{ref}}Q(s)$, where
\begin{align}
  \mathcal S_{\mathrm{ref}}Q(s)
  &\coloneqq
  \beta\log\int_{\mathcal A}
    e^{Q(s,a)/\beta}\,\muref(da\mid s),
  \nonumber\\
  (\mathcal T_{\mathrm{ref}}Q)(s,a)
  &\coloneqq
  r(s,a)+\gamma\,
  \mathbb E_{s'\sim P(\cdot\mid s,a)}
  [\mathcal S_{\mathrm{ref}}Q(s')].
  \label{eq:soft-bellman-operator}
\end{align}

\begin{proposition}[Fixed-reference Bellman consistency]
\label{prop:soft-bellman}
Assume bounded rewards, $\gamma\in[0,1)$, and a fixed reference kernel
$\muref$. Then $\mathcal S_{\mathrm{ref}}$ is nonexpansive in the sup norm and
$\mathcal T_{\mathrm{ref}}$ is a $\gamma$-contraction with a unique fixed point
$Q_{\mathrm{ref}}^\star$. The Gibbs policy in
Eq.~\ref{eq:gibbs-policy-main}, evaluated at $Q_{\mathrm{ref}}^\star$, is
optimal for the discounted objective regularized by
$-\beta\KL(\pi(\cdot\mid s)\|\muref(\cdot\mid s))$.
\end{proposition}

Hence the statewise BSDE update is consistent with a single discounted,
fixed-reference control problem. Because the reference policy is feasible with zero KL cost, the exact
fixed-reference optimum also weakly improves the reference in unregularized
discounted return.
Formal proof are given in Appendix~\ref{app:bellman}.

\begin{table*}[t]
  \centering
  \caption{Theory-verification (mean $\pm$ standard deviation
  over five independent parameter initializations).
  Endpoint KL is $D_{\mathrm{KL}}(\pi_\theta\Vert\pi^\star)$; path KL is the
  Euler estimate of $\frac12\mathbb E_{P_\theta}\int_0^T
  \lVert u_\theta-Z_t^\star\rVert^2dt$.}
  \label{tab:toy-theory-verification}
  \small
  \setlength{\tabcolsep}{4pt}
  \begin{tabular}{lrrrr}
    \toprule
    Problem & $|Y_0-Y_0^\star|$~\mbox{$\downarrow$}
      & $\mathbb E_{\mathrm{ref}}\!\int_0^T\!\lVert u_\theta-Z_t^\star\rVert^2dt$~\mbox{$\downarrow$}
      & Endpoint KL~\mbox{$\downarrow$} & Path KL~\mbox{$\downarrow$} \\
    \midrule
    Quadratic
      & $0.001136\!\pm\!0.000531$
      & $0.001397\!\pm\!0.000913$
      & $0.000380\!\pm\!0.000588$
      & $0.000454\!\pm\!0.000565$ \\
    Bimodal
      & $0.012305\!\pm\!0.009259$
      & $0.073109\!\pm\!0.005020$
      & $0.006867\!\pm\!0.003528$
      & $0.018831\!\pm\!0.002075$ \\
    \bottomrule
  \end{tabular}
\end{table*}

\section{Experiments}
\label{sec:experiments}
We evaluate VBCDP from two perspectives: whether the learned QBSDE recovers
the predicted Gibbs--Doob change of measure in controlled settings
(\emph{theoretical correctness}), and whether this mechanism yields effective
online policy improvement (\emph{substantive effectiveness}). While our main
focus is to establish this new RL mechanism and construct the resulting method,
we complement the standard Control Suite evaluation commonly used in RL studies with experiments on the more complex MicroDuck\footnote{MicroDuck: A 25 cm open-source biped: \url{https://pollen-robotics.com/microduck/}} robotic control
task, demonstrating that the proposed mechanism extends beyond canonical
control benchmarks. Qualitative MicroDuck results and behavioral analysis are
provided in Appendix~ Sec.\ref{app:qualitative-microduck}
.

\subsection{Controlled theory verification}
\label{sec:experiment-theory-verification}

We first test the central QBSDE correspondence in isolation,
without critic or environment error. Two one-dimensional Brownian problems
serve complementary purposes: a quadratic case tests recovery against a
closed-form QBSDE solution, while an asymmetric bimodal case tests whether the
learned control can realize the full non-Gaussian Gibbs reweighting. In both cases, $dX_t=dW_t$, $X_0=0$, and
$T=\beta=1$, and both networks are trained from scratch. Success therefore
requires simultaneous agreement in the initial value $Y_0$, the drift
$Z_t$, and the induced endpoint law.
In online RL, the terminal potential is \mbox{$G_s=Q(s,A_T)/\beta$}
and varies with the state and critic updates.

For both tests, we use a profiled finite-bank realization of the
statewise actor objective in \mbox{Eq.~\ref{eq:control-bsde-loss}}, eliminating the
shared per-state scalar offset across the $K$ paths while estimating
$Y_0$ separately:
\begin{equation}
\begin{gathered}
\mathcal L_Z^{\mathrm{prof}}
  =\frac1K\sum_k(r_k-\bar r)^2,\\
  r_k=\sum_n\!\left(
    -\tfrac12u_{k,n}^2\Delta t+u_{k,n}\Delta W_{k,n}
  \right)-G(X_T^k),
\end{gathered}
\label{eq:toy-profiled-objective}
\end{equation}
while the value network separately estimates
$\log\!\left(K^{-1}\sum_k e^{G(X_T^k)}\right)$.
This centering follows the path-space log-variance principle \citep{nuesken2021pathspace,richter2024sampling}, here applied to critic-induced Gibbs policy improvement.

The first test uses $G(x)=-(x-1)^2$, for which the QBSDE has the closed-form
solution
\begin{equation}
\begin{gathered}
Y^\star(t,x)=-\tfrac12\log D_t-\frac{(x-1)^2}{D_t},\\
  Z^\star(t,x)=\frac{2(1-x)}{D_t},
  \quad D_t=1+2(1-t),
\end{gathered}
\label{eq:toy-quadratic-oracle}
\end{equation}
giving $Y_0^\star=-0.88263948$ and
$\pi^\star=\mathcal N(2/3,1/3)$. This case directly tests whether the learned
value, drift, and terminal distribution recover their exact counterparts.
\begin{figure*}[t]
  \centering
  \includegraphics[width=0.94\textwidth]{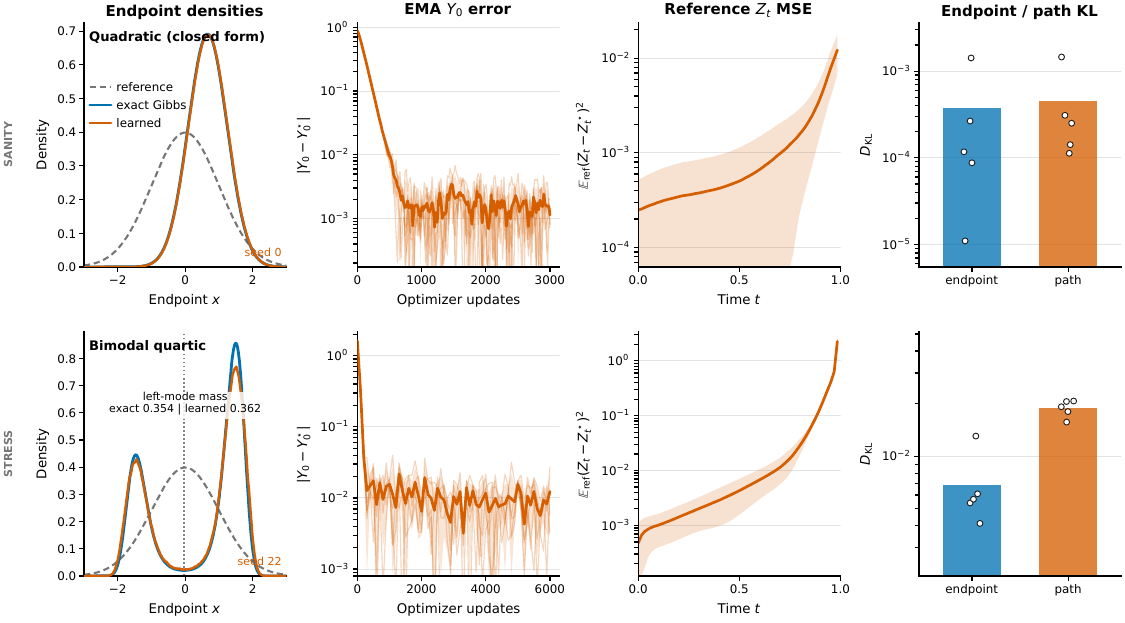}
  \caption{Controlled theory verification. Upper row is the closed-form quadratic check and the lower row the asymmetric bimodal stress test. Columns show the reference, exact Gibbs, and representative learned endpoint densities; EMA $Y_0$ error during training; held-out reference-law $Z_t$ MSE over time; and forward endpoint/path KL. Thin traces and dots are five independent training seeds, thick traces/bars are means, and shaded regions show standard deviation. }
  \label{fig:toy-theory-verification}
\end{figure*}

The second test uses the asymmetric double well $G(x)=-0.7\bigl(x^2-1.6^2\bigr)^2+0.22x$,
whose Gibbs tilt redistributes probability between two separated modes.
Numerical integration provides the corresponding reference solution and exact
endpoint law, with modes at $-1.4660$ and $1.5017$ and left/right masses
$0.35371/0.64629$. This harder case tests whether the learned QBSDE reproduces
the required multimodal mass transfer.

Table~\ref{tab:toy-theory-verification} and
Figure~\ref{fig:toy-theory-verification} show that the quadratic solution is
recovered to near the finite-step numerical floor. Relative to zero control,
endpoint/path KL decrease by 99.97\%/99.96\%. In the bimodal test, the
Brownian reference has left/right mass $0.48584/0.51416$, whereas the learned
endpoint has $0.35854\!\pm\!0.00925$ and
$0.64146\!\pm\!0.00925$. Thus the controller realizes 96.3\% of the required
rightward mass transfer. Both modes and the intervening valley remain in
every seed; mean absolute left/right mode-location errors are $0.0350$ and
$0.0173$. These results demonstrate agreement in mode locations, probability masses, and the intervening valley.

\begin{table*}[t]
  \centering
  \caption{Final return at 250k environment steps.
  \textbf{Bold} marks the best mean in a row and \underline{underlining} the second best.}
  \label{tab:main-results}
  \scriptsize
  \setlength{\tabcolsep}{2.45pt}
  \resizebox{\textwidth}{!}{%
  \begin{tabular}{lrrrrrrrr}
    \toprule
    Task & VBCDP & RFM & DQS & MaxEntDP & QSM & QVPO & QGPO & SAC \\
    \midrule
    Cartpole Swingup
      & $846.41\!\pm\!2.93$
      & $861.74\!\pm\!10.09$
      & $\underline{867.55\!\pm\!11.46}$
      & $865.82\!\pm\!5.74$
      & $660.36\!\pm\!20.37$
      & $860.04\!\pm\!3.42$
      & \mbox{$775.26\!\pm\!162.78$}
      & $\mathbf{870.19\!\pm\!6.69}$ \\
    Finger Spin
      & $876.40\!\pm\!3.67$
      & $946.82\!\pm\!17.40$
      & $390.43\!\pm\!254.96$
      & $943.81\!\pm\!64.66$
      & $584.52\!\pm\!42.22$
      & $\mathbf{976.03\!\pm\!8.12}$
      & \mbox{$870.94\!\pm\!5.13$}
      & $\underline{967.50\!\pm\!16.84}$ \\
    Finger Turn Hard
      & $\underline{698.06\!\pm\!39.88}$
      & $\mathbf{706.96\!\pm\!177.30}$
      & $133.10\!\pm\!72.61$
      & $520.73\!\pm\!93.68$
      & $370.26\!\pm\!82.20$
      & $682.11\!\pm\!146.76$
      & \mbox{$547.05\!\pm\!52.55$}
      & $576.24\!\pm\!117.67$ \\
    Fish Swim
      & $\mathbf{454.08\!\pm\!24.57}$
      & $\underline{366.26\!\pm\!28.80}$
      & $203.16\!\pm\!37.09$
      & $113.46\!\pm\!20.28$
      & $249.55\!\pm\!119.55$
      & $276.70\!\pm\!102.29$
      & \mbox{$180.10\!\pm\!13.09$}
      & $106.91\!\pm\!34.70$ \\
    Fish Upright
      & $\mathbf{893.86\!\pm\!9.89}$
      & $\underline{850.13\!\pm\!33.25}$
      & $513.70\!\pm\!110.46$
      & $772.92\!\pm\!18.96$
      & $782.73\!\pm\!56.57$
      & $780.28\!\pm\!50.19$
      & \mbox{$713.83\!\pm\!44.63$}
      & $829.76\!\pm\!28.71$ \\
    Walker Walk
      & $916.93\!\pm\!8.02$
      & $957.71\!\pm\!1.36$
      & $930.36\!\pm\!50.33$
      & $943.61\!\pm\!33.77$
      & $\mathbf{964.31\!\pm\!2.77}$
      & $929.19\!\pm\!57.01$
      & \mbox{$927.91\!\pm\!7.31$}
      & $\underline{959.37\!\pm\!16.86}$ \\
    \bottomrule
  \end{tabular}%
  }
\end{table*}
\vspace{-3mm}
Both energies are bounded above but unbounded below. Their exponential tilts
and required polynomial moments are nevertheless integrable under the
Gaussian reference, so the density-martingale and Girsanov identities used in
the tests remain valid; these experiments therefore check the integrable
Gaussian extension beyond the bounded-$Q$ sufficient assumption of the main
theorem.

\subsection{Offline-to-online protocol}
\label{sec:experiment-protocol}

We use six continuous-control tasks from the DeepMind Control Suite
\citep{tassa2018deepmind}: Cartpole Swingup, Finger Spin, Finger Turn Hard,
Fish Swim, Fish Upright, and Walker Walk. Returns are
undiscounted sums over the standard 1,000-step episode horizon.

Each task uses 20k offline replay transitions selected from a 50k-transition
collection generated by a saved RFM teacher; Appendix~\ref{app:offline-preparation}
documents the data and preparation work.
For each task, we fit critic-free conditional DDPMs to these
state--action pairs and distill its endpoint samples into a forward Brownian
control $z_0$. The distillation regresses to a Rao--Blackwellized mixture of
Brownian-bridge controls and includes a terminal distribution-matching loss. After held-out and rollout
validation, we set $z_{\mathrm{ref}}=z_0$ and freeze it for all online
updates. Appendix~\ref{app:reference-construction} gives the full construction
and acceptance procedure. During online learning, each VBCDP minibatch
contains 50\% immutable behavior data and 50\% online replay.

\begin{figure*}[t]
  \centering
\includegraphics[width=0.95\linewidth]{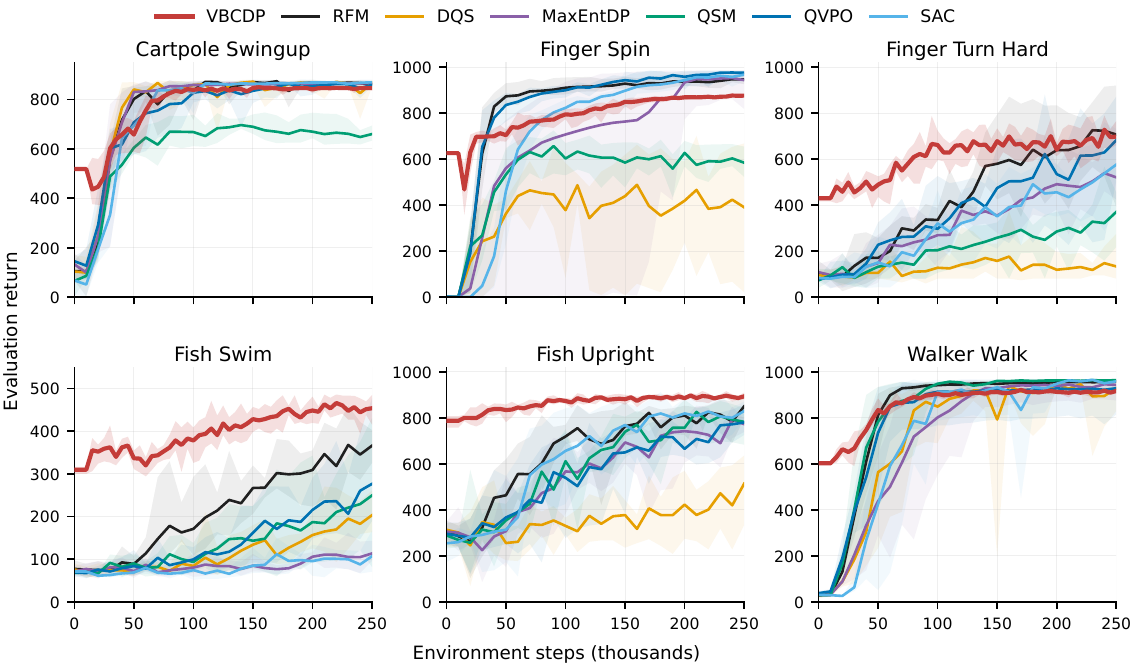}
  \caption{Return versus online environment interactions. VBCDP starts from an
  offline-trained reference policy. Evaluated on its own, this policy scores
  602.5 on Walker Walk and 787.5 on Fish Upright. The other methods plotted here train from scratch.
  Lines show five-seed means and shading spans the seed-wise range.}
  \label{fig:training-curves}
\end{figure*}
\subsection{Main results}
\label{sec:experiment-main}

We compare VBCDP with RFM, DQS, MaxEntDP, QSM, QVPO, QGPO, and SAC
\citep{li2026reverse,jain2025dqs,dong2025maxentdp,psenka2024qsm,
ding2024qvpo,lu2023contrastive,haarnoja2018sac}. All methods use five training seeds and
250k online interactions, begin updating after 10k steps, and perform one
update per step. VBCDP  and QGPO are evaluated every 5k steps and the other baselines every
10k, each on the same 25 fixed evaluation seeds. Full configurations appear
in Appendix~\ref{app:experimental-details}.

Table~\ref{tab:reference-improvement} shows that VBCDP improves upon its matched frozen
reference on all six tasks. Mean gains range from $+106.40$ (13.51\%) on
Fish Upright to $+327.79$ (63.21\%) on Cartpole Swingup. In particular,
Cartpole rises from 518.61 to 846.41, Walker Walk from 602.51 to 916.93, and
Finger Spin from 626.16 to 876.40.

VBCDP is also competitive with the online baselines: it ranks first on Fish
Swim and Fish Upright and second on Finger Turn Hard, placing in the top two
on three of six tasks. Relative to RFM, it gains $+87.82$ on Fish Swim and
$+43.73$ on Fish Upright, remains close on Finger Turn Hard ($-8.90$), and
trails by $15.33$--$70.42$ on the other tasks.

Across seeds, VBCDP has the smallest final-return standard deviation on four
tasks and the highest worst-seed return on Finger Turn Hard, Fish Swim, and
Fish Upright. On Fish Swim, all five seed-level final returns lie between
415.82 and 485.14, showing that the earlier lower-tail failure does not
persist across training seeds. Per-task reference and seed statistics are
reported in Appendix~\ref{app:reference-improvement-results}.

To isolate the actor objective, we match offline data, the reference policy,
parameter initialization, and critic/value updates. VBCDP yields higher final stochastic
returns and learning-curve AUC than Direct Path Control on all six tasks at the same
250k interaction budget (Appendix~\ref{app:actor-objective-ablation}).

\subsection{Value-Only Computation and Efficiency}
\label{sec:experiment-value-only}
\begin{table*}[t]
  \centering
  \caption{Computational efficiency comparison on Walker Walk.}
  \label{tab:walker-walk-efficiency}
  \small
  \setlength{\tabcolsep}{3.0pt}
  \begin{tabular}{lrrrr}
    \toprule
    Method & Train min & Infer. ms & $Q$ forwards & $\nabla_a Q$ calls \\
    \midrule
    SAC                    & 0.035 & 0.381 & 0.0111B & 0.0037B \\
    QSM                    & 0.067 & 0.643 & 0.0111B & 0.0037B \\
    QGPO & 0.195 & 2.182 & 0.1217B & 0 \\

    RFM, 10 steps.         & 0.783 & 0.604 & 0.6120B & 0.1843B \\
    \textbf{VBCDP (ours)}                  & 1.137 & 0.454 & 0.0184B & 0 \\
    QVPO                   & 1.173 & 2.353 & 0.2581B & 0 \\
    MaxEntDP               & 1.269 & 0.919 & 1.8506B & 0 \\
    DQS                    & 1.540 & 1.023 & 3.6938B & 1.8432B \\
    \bottomrule
  \end{tabular}
\end{table*}
VBCDP uses scalar critic values with zero $\nabla_a Q$ evaluations.
Table~\ref{tab:walker-walk-efficiency} compares Walker Walk on one RTX A6000
with batch size 2048 and 1,000 environment steps (900 updates).
VBCDP and QGPO use randomized reference models for this computation-only profile.
QGPO's support-cache generation during training is included.
Timings exclude evaluation
and initialization warm-up. VBCDP ranks  fifth in training time and second
in inference speed. Relative to RFM, it uses $33.2\times$ fewer critic
forwards and eliminates 0.1843 billion action-gradient evaluations, but
takes 1.137 versus 0.783 minutes. It trains faster than QVPO, MaxEntDP,
and DQS; SAC and QSM use fewer critic forwards.
QGPO trains faster than VBCDP (0.195 versus 1.137 minutes), whereas VBCDP has lower
inference latency (0.454 versus 2.182 ms) and fewer critic forwards.
This profile measures computation, not learning performance or total offline preparation cost.
Additional batch-size results and comprehensive analysis are provided in the appendix Sec. \ref{app:efficiency-batch-scaling}.

\subsection{Solver Diagnostics and Temperature Sensitivity}
\label{sec:experiment-diagnostics}

\begin{table*}[htbp]
  \centering
  \begin{minipage}[b]{0.40\textwidth}
    \centering
    \caption{Temperature ablation.}
    \label{tab:beta-ablation}
    \small
    \setlength{\tabcolsep}{4pt}
    \begin{tabular}{rrrrr}
      \toprule
      $\beta$ & Final & Peak & AUC & Gain \\
      \midrule
      0.5 & 679.52 & 740.56 & 593.67 & $+262.80$ \\
      1.0 & 714.40 & 727.00 & 562.71 & $+297.68$ \\
      2.0 & 577.64 & 659.64 & 525.62 & $+160.92$ \\
      \bottomrule
    \end{tabular}
  \end{minipage}\hfill
  \begin{minipage}[b]{0.59\textwidth}
    \centering
    \caption{Soft-value Monte Carlo RMSE with fixed critics.}
    \label{tab:soft-value-path-count}
    \small
    \setlength{\tabcolsep}{4pt}
    \begin{tabular}{lrr}
      \toprule
      Task & \mbox{$K=8$} & \mbox{$K=128$} \\
      \midrule
      Finger Spin & 0.0303 & 0.00741 \\
      Walker Walk & 0.0668 & 0.0173 \\
      Fish Swim & 0.0842 & 0.0222 \\
      \bottomrule
    \end{tabular}
  \end{minipage}
\end{table*}

With the reference discretization fixed, $\beta$ controls the Gibbs tilt.
On Finger Turn Hard, $\beta=0.5$ gives the best peak and AUC, $\beta=1$ the
best final return, and $\beta=2$ is overly conservative; no single setting
optimizes all metrics.
Before online RL, a fresh-start diagnostic freezes the critic and reference,
reinitializes $V_\phi$ and $u_\theta$, and evaluates held-out terminal
consistency. It also tests Corollary~\ref{cor:gauge-invariance} by adding a
large state-only shift to $Q$ and checking that the control-gradient direction
is unchanged. All reported runs pass the finiteness, loss-improvement, and
gauge checks. On Fish Upright, held-out loss falls by 30.10\%, with zero
gauge-gradient relative error and a minimum cosine of $1.0$; the subsequent policy mean rises from 787.46 to 893.86. Task-dependent terminal-RMSE
floors necessitate task-specific accuracy thresholds.

Frozen-critic diagnostics quantify soft-value sampling error and show lower
Gibbs endpoint discrepancy than the frozen reference on all six tasks, with only a
marginal change on Walker Walk.
Table~\ref{tab:soft-value-path-count} isolates Monte Carlo sampling error
by holding the final critics fixed. Across 18 task/checkpoint cases, the absolute mean soft-value bias at the
native path count is at most 0.0364 reward units, and increasing \mbox{$K$} to 256
reduces Monte Carlo RMSE by \mbox{$4.13$--$5.89\times$}. Separately, finer Euler
resolution reduces path KL in the quadratic and bimodal controlled problems.
In full-budget path-count and Euler-step sweeps,
native stochastic returns are within 0.6\% of the best tested settings on Finger Spin
and Walker Walk (Appendix~\ref{app:solver-accuracy}).
\FloatBarrier

\section{Related Work}

\textbf{KL control:}
KL-regularized policy improvement Gibbs-tilts a reference policy
\citep{geist2019regularized}. Its path-space analogue underlies path-integral
control: Doob--Girsanov realizes the
terminal tilt as a drift correction
\citep{doob1957conditional,girsanov1960transforming,
daipra1991reciprocal}, while the log conditional-exponential martingale solves
an entropic quadratic BSDE \citep{kobylanski2000quadratic}.
For controlled diffusions, path-space log-variance objectives connect FBSDE residuals and normalization-invariant control estimation \citep{nuesken2021pathspace}; learned diffusion samplers further exploit this structure to avoid target-density derivatives \citep{richter2024sampling}. %

\textbf{Generative policies:}
Diffusion models provide expressive multimodal policy classes
\citep{wang2023diffusionpolicy}. Online methods differ in how they fit a
value-induced policy: QSM uses critic action-gradients; QVPO, DQS, and
DPMD/SDAC use, respectively, variational, energy-sampling, and
value-reweighted objectives; and DIME and MaxEntDP address the entropy and
inference terms of maximum-entropy policy iteration
\citep{psenka2024qsm,ding2024qvpo,jain2025dqs,ma2025efficient,
celik2025dime,dong2025maxentdp}. Recent unifications operate at the
endpoint-measure or estimator level: GeMPO derives target measures from
$f$-divergence-regularized improvement and fits them by reweighted flow
matching, while RFM casts value/noise- and gradient-based field estimators as
posterior means \citep{ma2026gempo,li2026reverse}. %

After matching the full reference path law and action coordinates, QGPO's
conditional log-exponential potential \citep{lu2023contrastive} corresponds to
\mbox{$Y$} with reversed diffusion time and inverse temperature \mbox{$1/\beta$}.
Under our dynamics, its gradient yields \mbox{$Z=\sigma\nabla_xY$}.
Our contribution couples the Bellman continuation \mbox{$\beta Y_0$} and generative
control \mbox{$Z$} from the same BSDE within one fixed-reference online actor--critic, learned by
log-moment fitting and the centered terminal-residual objective, respectively.
QGPO's critic backup uses a softmax-weighted mean of \mbox{$Q$}; VBCDP uses the
log-moment continuation in Eq.~\ref{eq:gibbs-policy-main}.

\textbf{Reward-guided generative modeling:}
Reward-guided generative modeling casts sampling as control that transports
endpoint utility backward through generative time. For pretrained diffusion
adaptation, \citet{uehara2024finetuning} derive an entropy-regularized control
problem and characterize how terminal rewards determine intermediate generative drifts; DiffCon gives the discrete-time counterpart through
desirability recursion and controlled kernels \citep{yang2026diffcon}. RSM connects path-space KL and Girsanov control to value-guided score regression for diffusion and flow models \citep{lee2026rewardscore}. In generative-policy
RL, AMDP propagates terminal $Q$-scores through adjoint matching, whereas SoftGAC optimizes the relative entropy of stochastic bridges
\citep{thilges2026amdp,he2026softgac}.
Generalized diffusion fine-tuning also admits FBSDE formulations and neural terminal-residual solvers \citep{wang2026fbsde}. Our focus is the joint use of the density-martingale QBSDE for generative drift estimation and fixed-reference Bellman continuation in online RL.

\section{Conclusion}
\label{sec:conclusion}

We recast reference-relative Boltzmann policy improvement as a path-space
change-of-measure problem. The Gibbs endpoint tilt induces a QBSDE whose
initial value $Y_0$ gives the soft value and whose martingale component $Z_t$
is the Doob--Girsanov drift that realizes the improved policy. This provides a
direct mechanism for converting scalar critic values into generative control
and reduces policy improvement to QBSDE estimation under a reference process.
VBCDP makes this representation computational without requiring critic action
gradients. Controlled experiments recover analytic Gibbs--Doob solutions, while
online experiments consistently improve the matched reference policies and
remain competitive with modern generative-policy baselines.

\subsection*{Reproducibility Statement
}

We have made every effort to ensure the reproducibility of our theoretical claims and empirical results. 
Complete proofs and approximation assumptions are provided in Appendix B. Experimental configurations, evaluation protocols, seed-level results, and computational accounting are provided in Appendix C. Additional qualitative evaluation is given in Appendix D. 

The implementation will be released as open-source software upon acceptance.

\subsection*{AI use statement}

We used LLM during the engineering phase of this work. The models assisted with troubleshooting and coding; and
drafting and editing portions of the supplementary qualitative analysis. They also supported targeted
searches and summaries of related technical resources for introduction section and related work section. 
LLM is used to polish the paper’s mathematical claims. 

AI agent-generated code and text were treated as drafts. The authors selected the
experiments and conclusions, remain responsible for checking the mathematical arguments, code,
analyses, and figures, and take responsibility for all claims and artifacts in the paper. 

No result is included solely on the basis of an LLM response.

\subsection*{Ethics statement}
This paper presents work whose goal is to advance the field
of Machine Learning. There are many potential societal consequences of our work, none which we feel must be specifically highlighted here.

\bibliography{references}
\bibliographystyle{icml2027}

\onecolumn
\appendix
\numberwithin{equation}{section}

\section{Behavior-Reference Construction}
\label{app:reference-construction}

This appendix records the critic-free construction of the reference control
used in the experiments. Its purpose is practical: the online BSDE requires a
forward controlled diffusion, while the offline behavior model is first fit as
a conventional reverse-time denoising model. The reference-construction stage
uses only state--action data and is completed before online RL.

\paragraph{Conditional diffusion behavior model.}
Bounded behavior actions are mapped to an unconstrained standardized latent,
\begin{equation}
  \widetilde a
  =\frac{\operatorname{atanh}(a)-\mu_a}{\sigma_a}.
  \label{eq:app-action-latent}
\end{equation}
A state-conditioned DDPM is trained with the standard noise-prediction loss
\citep{ho2020denoising,wang2023diffusionpolicy},
\begin{equation}
  \mathcal{L}_{\mathrm{DDPM}}(\omega)
  =\mathbb{E}_{(s,a),n,\varepsilon}
  \left\|
    \varepsilon-\varepsilon_\omega
    \!\left(\sqrt{\bar\alpha_n}\,\widetilde a
    +\sqrt{1-\bar\alpha_n}\,\varepsilon,s,n\right)
  \right\|_2^2.
  \label{eq:app-ddpm-bc}
\end{equation}

\paragraph{Distillation to a forward Brownian control.}
For a fixed state, draw endpoint latents $\{y^\ell\}_{\ell=1}^{L}$ from the
frozen DDPM together with behavior-action anchors, where
$y^\ell=\operatorname{atanh}(a^\ell)$, and set $\sigma=T^{-1/2}$. A Brownian
bridge to endpoint $y^\ell$ has control target
\begin{equation}
  b^\ell(t,x)=\frac{y^\ell-x}{\sigma(T-t)}.
  \label{eq:app-single-bridge}
\end{equation}
A single sampled endpoint is an ambiguous target when the behavior policy is
multimodal. We therefore average over the endpoint posterior. With
\begin{align}
  w_\ell(t,x)
  &\propto
  \exp\!\left(
    -\frac{\|x-(t/T)y^\ell\|_2^2}
    {2\sigma^2t(1-t/T)}
  \right),
  &
  \sum_{\ell=1}^{L}w_\ell(t,x)&=1,
  \label{eq:app-bridge-weights}
\end{align}
the Rao--Blackwellized Markov control is
\begin{equation}
  z_0^\star(t,x;s)
  =\sum_{\ell=1}^{L}w_\ell(t,x)b^\ell(t,x).
  \label{eq:app-posterior-bridge}
\end{equation}
We regress $z_0(t,x;s)$ to Eq.~(\ref{eq:app-posterior-bridge}) and add a
conditional energy-distance loss between terminal actions generated by the
finite-step Euler sampler and the endpoint bank. The terminal loss observes
discretization error that continuous-time drift regression alone does not.
Held-out denoising loss, bridge-fit loss. Once accepted, $z_0$ is frozen in all
reported online runs.

\section{Proofs and Approximation Boundaries}
\label{app:theory}

The entropy duality, Brownian change of measure, and regularized dynamic
programming ingredients used here are standard
\citep{boue1998variational,karatzas1991brownian,geist2019regularized}. We give
the derivations needed to show exactly how they connect the reference policy,
the BSDE actor, and the critic backup. Unless stated otherwise, the reference
is fixed, $\beta>0$, and $Q(s,\cdot)$ is bounded and measurable.

\subsection{Gibbs variational identity and BSDE realization}
\label{app:gibbs-bsde}

Fix a state $s$. Let $\Pref^s$ be the path law of
Eq.~(\ref{eq:reference-sde}), let $A_T=\tanh X_T$, and let
$\muref(\cdot\mid s)$ be its endpoint law. Define
\begin{equation}
  G\coloneqq\frac{Q(s,A_T)}{\beta},
  \qquad
  \mathcal{Z}_Q(s)\coloneqq\mathbb{E}_{\Pref^s}[e^G],
  \qquad
  Y_0(s)=\log\mathcal{Z}_Q(s).
  \label{eq:app-partition}
\end{equation}

\paragraph{Endpoint-space identity.}
Define
\begin{equation}
  \frac{d\pi_Q^\star(\cdot\mid s)}
  {d\muref(\cdot\mid s)}(a)
  =\frac{\exp(Q(s,a)/\beta)}{\mathcal{Z}_Q(s)}.
  \label{eq:app-gibbs-endpoint}
\end{equation}
For any $\pi\ll\muref$,
\begin{align}
  \KL(\pi\|\pi_Q^\star)
  &=\mathbb{E}_{A\sim\pi}
  \left[
    \log\frac{d\pi}{d\muref}(A)
    -\frac{Q(s,A)}{\beta}
    +\log\mathcal{Z}_Q(s)
  \right].
  \label{eq:app-kl-decomposition}
\end{align}
Rearranging gives
\begin{equation}
  \mathbb{E}_{\pi}Q(s,A)-\beta\KL(\pi\|\muref)
  =\beta Y_0(s)-\beta\KL(\pi\|\pi_Q^\star).
  \label{eq:app-gibbs-gap}
\end{equation}
The rightmost term is minimized only by $\pi_Q^\star$, proving part (i) of
Theorem~\ref{thm:scalar-to-drift} and
$\Vsoft[Q](s)=\beta Y_0(s)$.

\paragraph{Proof of Corollary~\ref{cor:gauge-invariance}.}
Let $Q'(s,a)=Q(s,a)+b(s)$ and write
$G'=Q'(s,A_T)/\beta=G+b(s)/\beta$. Since the state $s$ is fixed throughout
the inner diffusion,
\[
  M_t'
  =
  \mathbb{E}_{\Pref^s}[e^{G'}\mid\mathcal{F}_t]
  =
  e^{b(s)/\beta}
  \mathbb{E}_{\Pref^s}[e^G\mid\mathcal{F}_t]
  =
  e^{b(s)/\beta}M_t.
\]
Consequently,
\[
  Y_t'=\log M_t'=Y_t+\frac{b(s)}{\beta},
  \qquad
  Y_0^{Q'}(s)=Y_0^Q(s)+\frac{b(s)}{\beta}.
\]
Moreover, if $dM_t=M_tZ_t^\top dW_t$, then
\[
  dM_t'
  =
  e^{b(s)/\beta}dM_t
  =
  M_t'Z_t^\top dW_t.
\]
Uniqueness of the Brownian martingale representation therefore gives
$Z_t^{Q'}=Z_t^Q$ for $dt\otimes d\Pref^s$-almost every $(t,\omega)$.
Finally,
\[
  \frac{
    \exp(Q'(s,a)/\beta)
  }{
    \mathbb{E}_{\muref}
    [\exp(Q'(s,A)/\beta)]
  }
  =
  \frac{
    \exp(Q(s,a)/\beta)
  }{
    \mathbb{E}_{\muref}
    [\exp(Q(s,A)/\beta)]
  },
\]
so $\pi_{Q'}^\star(\cdot\mid s)=\pi_Q^\star(\cdot\mid s)$.

\paragraph{Quadratic BSDE.}
Let
\begin{equation}
  M_t\coloneqq\mathbb{E}_{\Pref^s}[e^G\mid\mathcal{F}_t],
  \qquad Y_t\coloneqq\log M_t.
  \label{eq:app-martingale}
\end{equation}
$M_t$ is a strictly positive uniformly integrable martingale. Under Brownian
martingale representation, there exists a predictable $Z_t$ such that
\begin{equation}
  dM_t=M_tZ_t^\top dW_t.
  \label{eq:app-m-representation}
\end{equation}
It\^o's formula applied to $Y_t=\log M_t$ yields
\begin{equation}
  dY_t=-\frac12\|Z_t\|_2^2dt+Z_t^\top dW_t,
  \qquad Y_T=G,
  \label{eq:app-bsde-proof}
\end{equation}
which proves part (ii). The shift calculation above changes $Y_t$ by
$b(s)/\beta$ but leaves $Z_t$ unchanged, proving
Corollary~\ref{cor:gauge-invariance}.

\paragraph{Markov feedback representation.}
When the reference diffusion is Markov and
\[
h(t,x;s)
:=
\mathbb E_{\Pref^s}
\!\left[e^{Q(s,A_T)/\beta}\mid X_t=x\right]
\]
is sufficiently regular, the conditional-exponential martingale satisfies
$Y_t=\log h(t,X_t;s)$ and
\[
Z_t=\sigma\nabla_x\log h(t,X_t;s).
\]
Hence the predictable martingale integrand admits a Markov feedback
representation $Z_t=Z(t,X_t;s)$, which motivates the state--time
parameterization of the neural residual control in Section~\ref{sec:bsde-equivalence}.

\paragraph{Doob--Girsanov realization.}
Define the tilted path law by
\begin{equation}
  \frac{d\Pstars}{d\Pref^s}
  =\frac{M_T}{M_0}
  =\exp\!\left(G-Y_0(s)\right)
  =\exp\!\left(
    \int_0^T Z_t^\top dW_t
    -\frac12\int_0^T\|Z_t\|_2^2dt
  \right).
  \label{eq:app-path-density}
\end{equation}
Under the usual Girsanov integrability condition,
$W_t^\star=W_t-\int_0^tZ_\tau d\tau$ is Brownian under $\Pstars$. Substituting
$dW_t=dW_t^\star+Z_tdt$ into Eq.~(\ref{eq:reference-sde}) gives
\begin{equation}
  dX_t=\sigma\bigl(z_{\mathrm{ref}}(t,X_t;s)+Z_t\bigr)dt
  +\sigma dW_t^\star.
  \label{eq:app-doob-drift}
\end{equation}
Because Eq.~(\ref{eq:app-path-density}) depends on the path only through
$A_T$, its endpoint law is Eq.~(\ref{eq:app-gibbs-endpoint}). This proves part (ii).

\paragraph{Path-space identity.}
For any $\mathbb{P}\ll\Pref^s$, the same KL decomposition gives
\begin{equation}
  \mathbb{E}_{\mathbb{P}}Q(s,A_T)
  -\beta\KL(\mathbb{P}\|\Pref^s)
  =\beta Y_0(s)-\beta\KL(\mathbb{P}\|\Pstars).
  \label{eq:app-path-gibbs-gap}
\end{equation}
Taking the supremum proves part (iii). For an admissible drift perturbation $u$,
Girsanov's formula also gives
\begin{equation}
  \KL(\mathbb{P}_u^s\|\Pref^s)
  =\frac12\mathbb{E}_{\mathbb{P}_u^s}
  \int_0^T\|u_t\|_2^2dt,
  \label{eq:app-control-energy-kl}
\end{equation}
so that
\begin{equation}
  \beta Y_0(s)
  =\sup_u\mathbb{E}_{\mathbb{P}_u^s}
  \left[Q(s,A_T)-\frac{\beta}{2}\int_0^T\|u_t\|_2^2dt\right],
  \label{eq:app-control-variational}
\end{equation}
with optimizer $u^\star=Z$.

\subsection{Decoupled multi-path BSDE solver}
\label{app:solver-implementation}

This subsection gives the numerical construction used in
Section~\ref{sec:learning}. Let $t_n=n\Delta t$ with $\Delta t=T/N$. For a
minibatch $\{s_i\}_{i=1}^B$, we freeze the target critic, the reference control,
and the sampled states. With even $K$, we draw $K/2$ Brownian increment arrays
and form antithetic partners by
$\Delta W_{i,k+K/2,n}=-\Delta W_{i,k,n}$. The reference paths follow
\begin{equation}
  X_{i,k,n+1}
  =X_{i,k,n}
  +\sigma z_{\mathrm{ref}}(t_n,X_{i,k,n};s_i)\Delta t
  +\sigma\Delta W_{i,k,n},
  \qquad X_{i,k,0}=0.
  \label{eq:reference-euler}
\end{equation}
Their terminal actions and labels are
$A_{i,k}=\tanh X_{i,k,N}$ and
$g_{i,k}=Q_{\psi^-}(s_i,A_{i,k})/\beta$. Since the target critic is frozen,
these labels are constants during both BSDE-network updates.

\paragraph{Stable value target.}
For $m_i=\max_k g_{i,k}$, we evaluate the sample log-moment as
\begin{equation}
  \widehat y_i
  =m_i+\log\!\left(
    \frac1K\sum_{k=1}^K e^{g_{i,k}-m_i}
  \right).
  \label{eq:app-stable-value-target}
\end{equation}
This target is inserted into Eq.~\ref{eq:value-anchor}. We maintain an
exponential moving average $\bar\phi$ of the value-network parameters and use
$V_{\bar\phi}$ for the critic continuation target.

\paragraph{Discrete BSDE recursion.}
For every frozen reference path, set
$S_{i,k,0}=0$ and propagate
\begin{equation}
\begin{gathered}
\text{}\\[3pt]
\text{\mbox{$\displaystyle S_{i,k,n+1} =S_{i,k,n} -\frac12\|u_\theta(t_n,X_{i,k,n};s_i,\beta)\|_2^2\Delta t +u_\theta(t_n,X_{i,k,n};s_i,\beta)^\top\Delta W_{i,k,n}.$}}
\end{gathered}
  \label{eq:bsde-euler}
\end{equation}
The resulting increment defines $r_{i,k}=S_{i,k,N}^{\theta}-g_{i,k}$, whose per-state centered residual is used in
Eq.~\ref{eq:control-bsde-loss}. A solver cycle first updates $\phi$ with
$\mathcal L_Y$, updates $\bar\phi$ by exponential averaging, and then updates
$\theta$ with $\mathcal L_Z$ while keeping $Q_{\psi^-}$ and the
reference-path bank fixed. Reusing the same paths within an inner solve reduces
sampling variation between the value and control objectives while preserving
their separate parameter updates.

\begin{algorithm}[htbp]
\caption{VBCDP online actor--critic updates}
\label{alg:vbcdp-online}
\small
\renewcommand{\algorithmicrequire}{\textbf{Input:}}
\begin{algorithmic}[1]
\REQUIRE Frozen reference \mbox{$z_{\mathrm{ref}}$}, offline replay \mbox{$\mathcal D_{\mathrm{off}}$}, temperature \mbox{$\beta$}, path count \mbox{$K$}, Euler steps \mbox{$N$}
\STATE Initialize \mbox{$z_\theta$} from \mbox{$z_{\mathrm{ref}}$}; initialize \mbox{$Q_\psi,V_\phi$} and their target copies \mbox{$Q_{\psi^-},V_{\bar\phi}$}.
\STATE Create online replay \mbox{$\mathcal D_{\mathrm{on}}$}; keep \mbox{$z_{\mathrm{ref}}$} and \mbox{$\mathcal D_{\mathrm{off}}$} fixed.
\FOR{each environment interaction}
  \STATE Use random actions for the first 10k interactions; thereafter sample the policy in Eq.~\ref{eq:controlled-policy}.
  \STATE Store \mbox{$(s,a,r,s',m)$} in \mbox{$\mathcal D_{\mathrm{on}}$}.
  \IF{past 10k interactions}
    \STATE Sample a minibatch with equal offline and online replay fractions.
    \STATE Update \mbox{$Q_\psi$} toward \mbox{$\sg[r+\gamma m\beta V_{\bar\phi}(s',\beta)]$} using Eq.~\ref{eq:critic-backup}.
    \STATE Draw \mbox{$K$} antithetic reference paths per state over \mbox{$N$} Euler steps using Eq.~\ref{eq:reference-euler}.
    \STATE Hold paths, Brownian increments, and \mbox{$Q_{\psi^-}$} fixed during the value and actor updates.
    \STATE Set \mbox{$g_{i,k}=\sg[Q_{\psi^-}(s_i,\tanh X^{\mathrm{ref}}_{i,k,N})/\beta]$}.
    \STATE Compute \mbox{$\widehat y_i=\operatorname{logsumexp}_k(g_{i,k})-\log K$}; fit \mbox{$V_\phi$} using Eq.~\ref{eq:value-anchor}.
    \STATE Update \mbox{$\bar\phi$} by exponential moving average.
    \STATE Accumulate \mbox{$S_{i,k,N}^\theta$} via Eq.~\ref{eq:bsde-euler} with \mbox{$u_\theta=z_\theta-z_{\mathrm{ref}}$}; set \mbox{$r_{i,k}=S_{i,k,N}^\theta-g_{i,k}$}.
    \STATE Center residuals within each state: \mbox{$\mathcal L_Z=\operatorname{mean}_{i,k}(r_{i,k}-\operatorname{mean}_j r_{i,j})^2$}.
    \STATE Compute \mbox{$\mathcal R_{\mathrm{ref}}$} from controlled and reference actions using common Brownian noise.
    \STATE Update \mbox{$\theta$} with \mbox{$\mathcal L_Z+\lambda_t\mathcal R_{\mathrm{ref}}$} and the configured gradient clipping.
    \STATE Update \mbox{$\psi^-$} by Polyak averaging at the configured interval.
  \ENDIF
\ENDFOR
\end{algorithmic}
\medskip
Here \mbox{$\sg$} denotes stop-gradient and \mbox{$m$} is the nonterminal mask.
The implementation regularizer \mbox{$\mathcal R_{\mathrm{ref}}$} is the mean squared
difference between controlled and reference endpoint actions, averaged over states,
paths, and action coordinates. Its weight \mbox{$\lambda_t$} follows the training
schedule. The actor update requires no critic action gradients.
\end{algorithm}

\FloatBarrier

\subsection{Terminal residual as a density-ratio error}
\label{app:density-ratio-proof}

Let $u$ satisfy the assumptions of
Proposition~\ref{prop:density-ratio-residual}. Girsanov's formula gives
\begin{equation}
  \log\frac{d\mathbb P_u^s}{d\Pref^s}
  =\int_0^T u_t^\top dW_t
  -\frac12\int_0^T\|u_t\|_2^2dt.
  \label{eq:app-u-density}
\end{equation}
Equation~\ref{eq:app-path-density} gives
$\log(d\Pstars/d\Pref^s)=Q(s,A_T)/\beta-Y_0(s)$. The Radon--Nikodym chain rule
therefore yields
\begin{align}
  \log\frac{d\mathbb P_u^s}{d\Pstars}
  &=\log\frac{d\mathbb P_u^s}{d\Pref^s}
    -\log\frac{d\Pstars}{d\Pref^s}
  \nonumber\\
  &=Y_0(s)+\int_0^T u_t^\top dW_t
    -\frac12\int_0^T\|u_t\|_2^2dt
    -\frac{Q(s,A_T)}{\beta}
  =\Rdens_u.
  \label{eq:app-density-ratio-residual}
\end{align}
Taking expectation under $\mathbb P_u^s$ gives
$\mathbb E_{\mathbb P_u^s}[\Rdens_u]
=\KL(\mathbb P_u^s\|\Pstars)$, proving
Proposition~\ref{prop:density-ratio-residual}. The KL divergence vanishes
exactly when the two path laws coincide, which proves
Corollary~\ref{cor:exact-terminal-consistency}. Under uniqueness of the
Girsanov drift representation, equality of the path laws further implies
$u=Z$ almost everywhere.

For the variance criterion, zero population variance makes $\Rdens_u$ a constant $c$ almost surely. Mutual absolute continuity and normalization then give $1=\mathbb E_{\Pstars}[e^{\Rdens_u}]=e^c$, hence $c=0$; the converse is immediate. Since subtracting the statewise constant $Y_0(s)$ leaves the variance unchanged, the profiled criterion does not require evaluating the exact initial value.

\subsection{Fixed-reference Bellman consistency}
\label{app:bellman}

This section formalizes why the statewise log-partition value used in
Eq.~\ref{eq:critic-backup} defines a single discounted control problem when
propagated across MDP transitions. Define
\begin{equation}
  \mathcal S_{\mathrm{ref}}Q(s)
  \coloneqq
  \beta\log\int_{\mathcal A}
  \exp\!\left(\frac{Q(s,a)}{\beta}\right)\muref(da\mid s).
  \label{eq:app-soft-state-operator}
\end{equation}
Let $\delta=\|Q_1-Q_2\|_\infty$. Since
$Q_1(s,a)\leq Q_2(s,a)+\delta$, monotonicity and translation equivariance of
the log-moment give
$\mathcal S_{\mathrm{ref}}Q_1(s)
\leq\mathcal S_{\mathrm{ref}}Q_2(s)+\delta$. Interchanging $Q_1$ and $Q_2$
yields
\begin{equation}
  \|\mathcal S_{\mathrm{ref}}Q_1
  -\mathcal S_{\mathrm{ref}}Q_2\|_\infty
  \leq\|Q_1-Q_2\|_\infty.
  \label{eq:app-soft-nonexpansive}
\end{equation}
Using Eq.~\ref{eq:soft-bellman-operator},
\begin{equation}
  \|\mathcal T_{\mathrm{ref}}Q_1
  -\mathcal T_{\mathrm{ref}}Q_2\|_\infty
  \leq\gamma\|Q_1-Q_2\|_\infty.
  \label{eq:app-bellman-contraction}
\end{equation}
Thus $\mathcal T_{\mathrm{ref}}$ is a $\gamma$-contraction and has a unique
bounded fixed point.

For a bounded continuation value $V$, set
$Q_V(s,a)=r(s,a)+\gamma
\mathbb E_{s'\sim P(\cdot\mid s,a)}V(s')$. Applying the endpoint Gibbs
identity statewise gives
\begin{equation}
  \sup_{\pi(\cdot\mid s)\ll\muref(\cdot\mid s)}
  \left\{
    \mathbb E_{a\sim\pi}Q_V(s,a)
    -\beta\KL(\pi(\cdot\mid s)\|\muref(\cdot\mid s))
  \right\}
  =\mathcal S_{\mathrm{ref}}Q_V(s).
  \label{eq:app-regularized-dp-step}
\end{equation}
Standard discounted dynamic programming therefore identifies the fixed point
with the optimum of
\begin{equation}
  \mathbb E_\pi\sum_{t\geq0}\gamma^t
  \left[
    r(S_t,A_t)
    -\beta\log
    \frac{d\pi(\cdot\mid S_t)}{d\muref(\cdot\mid S_t)}(A_t)
  \right],
  \label{eq:app-regularized-return}
\end{equation}
and the statewise optimizer is the Gibbs policy in
Eq.~\ref{eq:gibbs-policy-main}. This proves
Proposition~\ref{prop:soft-bellman}.

\begin{corollary}[Ideal fixed-reference improvement]
\label{cor:ideal-reference-improvement}
Let $\pi_{\mathrm{ref}}^\star$ be the policy in
Proposition~\ref{prop:soft-bellman}. For every initial-state law $\rho$,
\begin{equation}
  J_\rho(\pi_{\mathrm{ref}}^\star)
  \geq
  J_\rho(\muref)
  +\beta\mathcal D_{\gamma,\rho}
   (\pi_{\mathrm{ref}}^\star\|\muref)
  \geq J_\rho(\muref),
  \label{eq:app-regularized-dominance}
\end{equation}
where $\mathcal D_{\gamma,\rho}$ is the discounted expected statewise KL.
\end{corollary}

The reference policy is feasible and incurs zero relative-entropy penalty, so
optimality of $\pi_{\mathrm{ref}}^\star$ for
Eq.~\ref{eq:app-regularized-return} gives the first inequality; nonnegativity
of KL gives the second. These are fixed-reference population results. Finite path banks, target-network lag, and function approximation affect the numerical realization of these population results.

\subsection{Finite path banks, and numerical meaning}
\label{app:approximations}

\paragraph{Stable log-sum-exp is exact.}
For $m=\max_k g_k$,
\begin{equation}
  \log\!\left(\frac1K\sum_{k=1}^Ke^{g_k}\right)
  =m+\log\!\left(\frac1K\sum_{k=1}^Ke^{g_k-m}\right),
  \label{eq:app-logsumexp-identity}
\end{equation}
so the stabilization in Eq.~(\ref{eq:value-anchor}) changes only the
numerics.

\paragraph{Finite-$K$ log-moment bias.}
For terminal energies $G_1,\ldots,G_K$ with the correct marginal law, set
$\widehat Y_K=\log(K^{-1}\sum_ke^{G_k})$. Concavity of $\log$ gives
\begin{equation}
  \mathbb{E}\widehat Y_K
  \leq\log\mathbb{E}_{\mathrm{ref}}e^G=Y_0.
  \label{eq:app-jensen-bias}
\end{equation}
Antithetic pairing can reduce variance this
Jensen bias. The estimator is consistent under the usual law-of-large-numbers
conditions.

\section{Experimental and Reproducibility Details}
\label{app:experimental-details}

The complete code will be released as open source upon acceptance.

\subsection{Online training configuration}

All methods run for 250k environment steps with a replay capacity of 250k,
begin updates after 10k steps, and take one gradient update per environment
step. VBCDP  and QGPO use batch size 128; the other comparison methods use their released
batch size of 256. VBCDP minibatches contain equal-sized samples from the
immutable behavior subset and online replay. Its critic is a single scalar
$Q$ network with learning rate $3\times10^{-4}$, discount 0.99, target rate
0.005. The default critic architecture is
$256\times2$, with $128\times2$ used for Cartpole Swingup, Finger Spin, and
Walker Walk. In contrast, the comparison implementations retain their native
two-$Q$ critics. Each reported VBCDP result uses the single critic described
above.

The policy temperature is $\beta=0.5$ except for Finger Spin. The frozen
behavior reference has its own discretization temperature
$\beta_{\mathrm{prior}}=1$. Policy $\beta$ controls the Gibbs tilt, while the
reference remains fixed under its original discretization. The actor
learning rate is $3\times10^{-5}$ unless specified below, its gradient norm is
capped at 0.3, and its update is ramped linearly over 20k steps.  The
profiled, path-relative control loss \mbox{(Eq.~\ref{eq:control-bsde-loss})} removes the per-state $Y_0$ intercept,
while a separate value loss fits the absolute soft value for critic continuation. 

Table~\ref{tab:task-profiles} lists the task-specific numerical
configurations. The controller entry is hidden width $\times$ number of
hidden layers; the default value network is $512\times4$, with $128\times3$
used for Cartpole Swingup, Finger Spin, and Walker Walk.  

\begin{table*}[t]
  \centering
  \caption{Task-local VBCDP numerical profiles used for all five reported
  seeds. Offline solver updates are completed before online interaction.}
  \label{tab:task-profiles}
  \small
  \setlength{\tabcolsep}{4pt}
  \resizebox{\textwidth}{!}{%
  \begin{tabular}{lrrrrl}
    \toprule
    Task & Euler steps & Brownian paths/state & Controller  & Offline solver updates & Online collection \\
    \midrule
    Cartpole Swingup & 40 & 8  & $128\times3$ & 30k & stochastic \\
    Finger Spin      & 10 & 8  & $128\times3$ & 30k & stochastic \\
    Finger Turn Hard & 20 & 16 & $512\times4$ & 20k & stochastic \\
    Fish Swim        & 20 & 8  & $512\times4$ & 10k & --- \\
    Fish Upright     & 5  & 8  & $512\times4$ & 20k & stochastic \\
    Walker Walk      & 5  & 8  & $96\times6$  & 30k & stochastic \\
    \bottomrule
  \end{tabular}
  }
\end{table*}

Cartpole's matched return is
518.61; Walker Walk's is 602.51;
and Finger Spin's is 626.16. All
three profiles use a controller learning rate of $10^{-3}$ decayed to
$3\times10^{-4}$ over 30k updates. Finger Spin uses policy temperature
$\beta=0.1$; the other tasks use 0.5. Each retains batch size 128, eight
Brownian paths per state. All five reported
seeds reuse the same task-specific prior and matching 30k fresh-start
certificate.

\subsection{Baseline configurations}

 The from-scratch baselines retain the method-specific algorithmic and sampling settings
of original released implementations without modification.
Environment wrappers, episode length, online interaction budget, update
ratio, and evaluation seeds are matched with VBCDP. Common instrumentation
records critic evaluations, critic action-gradient evaluations, training
wall-clock time, and inference latency. See source codes in \url{https://github.com/tyuxie/RFM}.
QGPO's offline preparation and online training are detailed in
Appendix~\ref{app:qgpo-adaptation}.

\subsection{Evaluation, aggregation, and curve construction}

For each of the 48 method--task pairs, we run independent training seeds
$1,\ldots,5$. VBCDP and QGPO are evaluated every 5k steps and the other baselines every
10k. Each checkpoint is the mean, standard deviation, and minimum over 25 episodes with fixed
environment seeds $0,\ldots,24$. 

Table~\ref{tab:main-results} first takes the 25-episode mean for each training
seed and then reports the mean and population standard deviation across the
five training seeds. The reported standard deviation measures variation across
training runs. Figure~\ref{fig:training-curves}
uses only checkpoints present for all five seeds of a method--task pair. At
each such step, the solid line is the arithmetic mean of the five evaluation
means and the band spans their minimum and maximum. The curves are direct
pointwise summaries of the raw evaluations from all five prespecified seeds at
their recorded common checkpoints, and endpoint results use the final
checkpoint. AUC is computed by trapezoidal integration of each seed's
evaluation means over environment steps and divided by 250k.

\subsection{Reference-relative improvement}
\label{app:reference-improvement-results}

Table~\ref{tab:reference-improvement} reports the method's offline-to-online
comparison separately from the from-scratch benchmark. ``Reference'' is
the exact frozen Brownian policy evaluated within each VBCDP seed; hence both
columns are averaged over the same five training/evaluation seed pairings.
VBCDP improves the matched mean reference on all six tasks, and every
individual final seed in Table~\ref{tab:vbcdp-seeds} also exceeds its matched
reference.

\begin{table*}[t]
  \centering
  \caption{Five-seed improvement over the frozen deployed reference. Standard
  deviations are across training seeds; ``Min final'' is the worst final seed
  mean.}
  \label{tab:reference-improvement}
  \small
  \setlength{\tabcolsep}{6pt}
  \begin{tabular}{lrrrrr}
    \toprule
    Task & Reference & VBCDP final & Min final & Gain & Gain (\%) \\
    \midrule
    Cartpole Swingup & $518.61\!\pm\!0.00$  & $846.41\!\pm\!2.93$  & 841.89 & $+327.79$ & $+63.21$ \\
    Finger Spin      & $626.16\!\pm\!0.00$  & $876.40\!\pm\!3.67$  & 869.64 & $+250.24$ & $+39.96$ \\
    Finger Turn Hard & $430.02\!\pm\!10.86$ & $698.06\!\pm\!39.88$ & 661.56 & $+268.05$ & $+62.33$ \\
    Fish Swim        & $309.80\!\pm\!8.15$  & $454.08\!\pm\!24.57$ & 415.82 & $+144.29$ & $+46.58$ \\
    Fish Upright     & $787.46\!\pm\!24.48$ & $893.86\!\pm\!9.89$  & 879.72 & $+106.40$ & $+13.51$ \\
    Walker Walk      & $602.51\!\pm\!0.00$  & $916.93\!\pm\!8.02$ & 909.05 & $+314.42$ & $+52.18$ \\
    \bottomrule
  \end{tabular}
\end{table*}

\begin{table*}[t]
  \centering
  \caption{VBCDP final 250k return for each training seed. These are the five
  values aggregated in the VBCDP column of Table~\ref{tab:main-results}.}
  \label{tab:vbcdp-seeds}
  \small
  \setlength{\tabcolsep}{8pt}
  \begin{tabular}{lrrrrr}
    \toprule
    Task & Seed 1 & Seed 2 & Seed 3 & Seed 4 & Seed 5 \\
    \midrule
    Cartpole Swingup & 847.23 & 841.89 & 850.04 & 848.50 & 844.37 \\
    Finger Spin      & 876.48 & 880.72 & 877.36 & 869.64 & 877.80 \\
    Finger Turn Hard & 765.68 & 663.28 & 720.28 & 661.56 & 679.52 \\
    Fish Swim        & 451.72 & 485.14 & 442.47 & 475.27 & 415.82 \\
    Fish Upright     & 910.22 & 894.52 & 879.72 & 889.52 & 895.33 \\
    Walker Walk      & 918.85 & 931.30 & 915.43 & 910.05 & 909.05 \\
    \bottomrule
  \end{tabular}
\end{table*}

\subsection{Unified metrics and cost accounting}

 The runs shown in Figure~\ref{fig:training-curves} use JAX in float32 on NVIDIA RTX A6000 GPUs. Every evaluation
checkpoint is written both to the logger and a per-seed CSV. Common fields are
evaluation return mean/standard deviation/minimum, return AUC, cumulative
training wall-clock, peak GPU memory, action-inference latency, policy sampling
steps, action candidates, cumulative scalar-$Q$ forwards, scalar-$Q$ forwards
per environment step, cumulative $\nabla_aQ$ calls and their wall-clock, and
environment steps. Importance-sampling methods additionally record effective
sample size, ESS ratio, and maximum normalized importance weight. VBCDP also
records terminal BSDE RMSE, Monte Carlo $Y_0$ RMSE, control-gradient norm,
cumulative BSDE-inner-solve wall-clock, and terminal-label reuse factor $M$.

Q-forward, Q-action-gradient, BSDE, and wall-clock fields accumulate across
episode boundaries. Logical batched calls are counted at the
scalar action-value level so that different candidate and particle counts are
visible. The unified records directly support return versus environment steps,
training wall-clock, cumulative Q forwards, and cumulative Q action-gradient
calls. VBCDP's cumulative Q-action-gradient count and time are exactly zero in
all reported runs.

Reported online training wall-clock covers training between evaluations;
evaluation time and offline reference fitting lie outside this interval. The
VBCDP online environment-step axis likewise begins after offline data
collection. Endpoint and curve comparisons therefore use the cost of online
adaptation after reference construction as their accounting basis.
Complete-pipeline cost lies outside this basis.

\subsection[QGPO configuration]{QGPO configuration}
\label{app:qgpo-adaptation}

We implement QGPO \citep{lu2023contrastive} in JAX. Its behavior diffusion is pretrained
and then frozen; its twin critics and separate guidance network are updated during online interaction.
The online replay schedule adapts QGPO's published offline training procedure to the shared
interaction and update budget.

\paragraph[Data and training budgets.]{Data and training budgets.}
QGPO receives the same immutable 20k-transition replay subset and access to
preparation data as VBCDP: offline/teacher and DAgger labels, and samples from the frozen
reference. These preparation sources are additional to the 20k replay subset.
Its behavior diffusion receives 20k pretraining updates with batch size 256,
sampling offline/teacher labels and saved reference-policy labels with equal probability.
QGPO selects its behavior checkpoint using held-out denoising loss, without environment-return
selection. Exact duplicate states remain together in an 80/20 training/validation split.
QGPO then collects 250k online transitions, including 10k random warm-up transitions,
and performs 240k online updates with batch size 128 and equal offline/online replay fractions.

\paragraph[QGPO implementation.]{QGPO implementation.}
The behavior model uses the released VP diffusion with residual U-Net widths 512/256/128
and denoising-score training. The twin critics each have three 256-unit ReLU layers;
the guidance network has four 256-unit SiLU layers. Behavior pretraining uses Adam at
\mbox{$10^{-4}$}, and critic and guidance updates use Adam at
\mbox{$3\times10^{-4}$}. The discount is 0.99 and the target update rate is 0.005.
We retain QGPO's softmax-weighted mean-Q backup, normalized finite-support contrastive
guidance loss, and 16 behavior support actions, with critic weighting parameter 1
and guidance inverse temperature 3. The critic backup is not VBCDP's log-moment continuation.

Actions are generated by the second-order singlestep DPM-Solver++ sampler with 15
function evaluations, a uniform time grid, and terminal time
\mbox{$10^{-3}$}. Support actions are cached per replay transition, with new
online transitions populated lazily. Support samples remain unclipped; actions sent to the
environment are clipped to its bounds. We use unscaled Control Suite rewards.
The port retains the released network structures, losses, and sampler, while using JAX
initialization and random streams. Numerical checks compare the critic backup and guidance
loss with their defining formulas and the sampler with the released implementation.

\paragraph[Evaluation and aggregation.]{Evaluation and aggregation.}
QGPO is evaluated before interaction and every 5k online steps on the same
25 environment seeds, with 1,000-step episodes. Final returns use the 250k checkpoint,
without selecting a peak-return checkpoint. Table~\ref{tab:main-results} reports
the mean and population standard deviation across five independent training seeds.
Each seed's stochastic return is averaged over the 25 evaluation episodes, with fresh
diffusion noise at each action step. Separate evaluation randomness leaves training unaffected.

\paragraph[Computation and preparation costs.]{Computation and preparation costs.}
The QGPO adaptation runs use A100 GPUs and JAX in float32.
Behavior pretraining takes 68.9--75.7 seconds per task; total recorded runtime is
46.8--55.0 minutes per task, including preparation, compilation, and evaluation.
Teacher training, data collection, and reference construction are shared inputs;
their full costs are not reconstructed here or assumed to be zero.

For Table~\ref{tab:walker-walk-efficiency}, QGPO runs on the same RTX A6000
hardware as the other methods, using Walker Walk, batch size 2048, 1,000 interactions,
and 900 updates after 100 random warm-up steps. Its randomly initialized behavior model
provides a computation-only profile, analogous to VBCDP's randomized-reference condition.
Training time includes support generation and cache maintenance; it excludes evaluation,
initial JIT warm-up, and offline preparation. Inference latency measures the complete guided
sampler for one observation. The logical Q-forward count includes both critic heads and
all support actions. QGPO requires no critic action gradients, but it differentiates the
separate guidance network during sampling, and that work is included in the timings.

\subsection{Computational efficiency across batch sizes}
\label{app:efficiency-batch-scaling}

We complement Table~\ref{tab:walker-walk-efficiency} with a Walker Walk
batch-size sweep over
$B\in\{1,64,128,256,512,1024,2048,4096\}$.
The study examines how batch size affects relative training efficiency
and sampled-transition throughput, alongside critic workload and
single-observation inference latency.

\paragraph{Experimental protocol.}
 VBCDP, RFM, DQS, MaxEntDP, QSM, QVPO, and SAC run sequentially on one NVIDIA RTX A6000 in float32,
using seed~3, 1,000 environment steps, a replay capacity of 5,000, and
900 updates following the first 100 interaction steps.
Batch sizes are matched across methods, while each method retains its
native architecture and sampler count. The resulting 56 runs compare
the configured implementations at matched interaction and update budgets,
with one run per configuration.
QGPO is measured separately at batch size 2048 for Table~\ref{tab:walker-walk-efficiency};
it is not included in this batch-size sweep.
Replay sampling uses replacement, including when $B$ exceeds the number
of collected transitions; each run therefore processes $900B$ sampled
training transitions, with reuse.

VBCDP uses five diffusion steps, eight Brownian paths per state, one
BSDE inner update, a $96\times6$ controller, a $128\times3$ value network,
a single $128\times2$ critic, and fixed $\beta=0.5$.
For this computation benchmark, the reference parameter tensors are
independently resampled using seed~20260922 and the corresponding
source-tensor standard deviations. The reference architecture,
normalization, and action interface are retained, and the same frozen
randomized reference is used across all batch sizes.
Training retains the original behavior-data mixture: half of each
even-sized batch comes from the behavior dataset and half from online
replay; at $B=1$, rounding selects only online replay.

\begin{figure*}[t]
  \centering
  \includegraphics[width=0.98\textwidth]{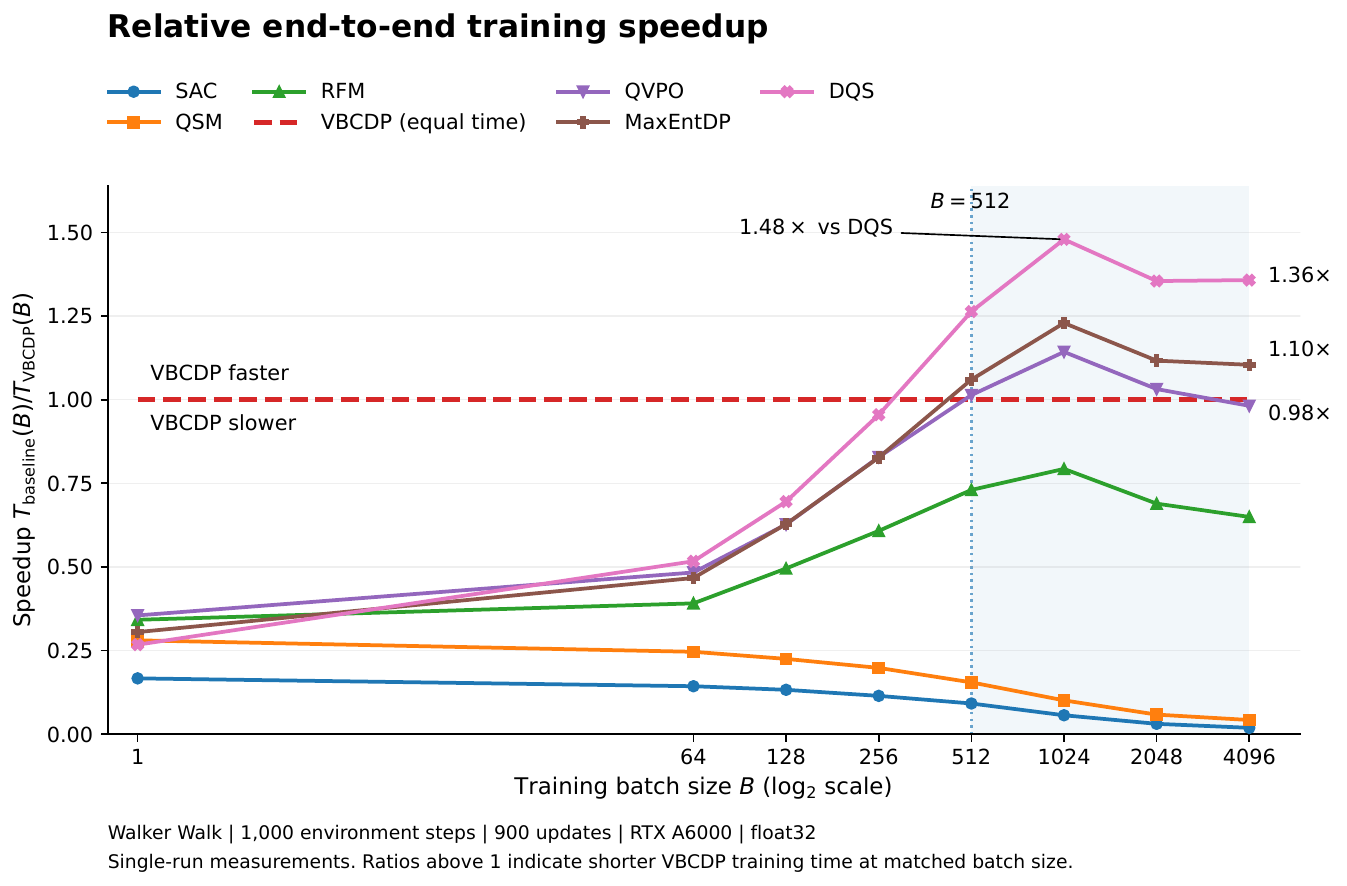}
  \caption{Relative end-to-end training speedup on Walker Walk.
  Each curve reports
  $S_m(B)=T_m(B)/T_{\mathrm{VBCDP}}(B)$
  at matched training batch size, using 1,000 environment steps
  and 900 updates.
  Values above the horizontal unit line indicate shorter VBCDP
  training time.
  The shaded region marks $B\geq512$, where VBCDP trains faster
  than DQS and MaxEntDP at every tested batch size.
  Each configuration is measured once.}
  \label{fig:efficiency-batch-speedup}
\end{figure*}

\begin{figure*}[t]
  \centering
  \includegraphics[width=0.98\textwidth]{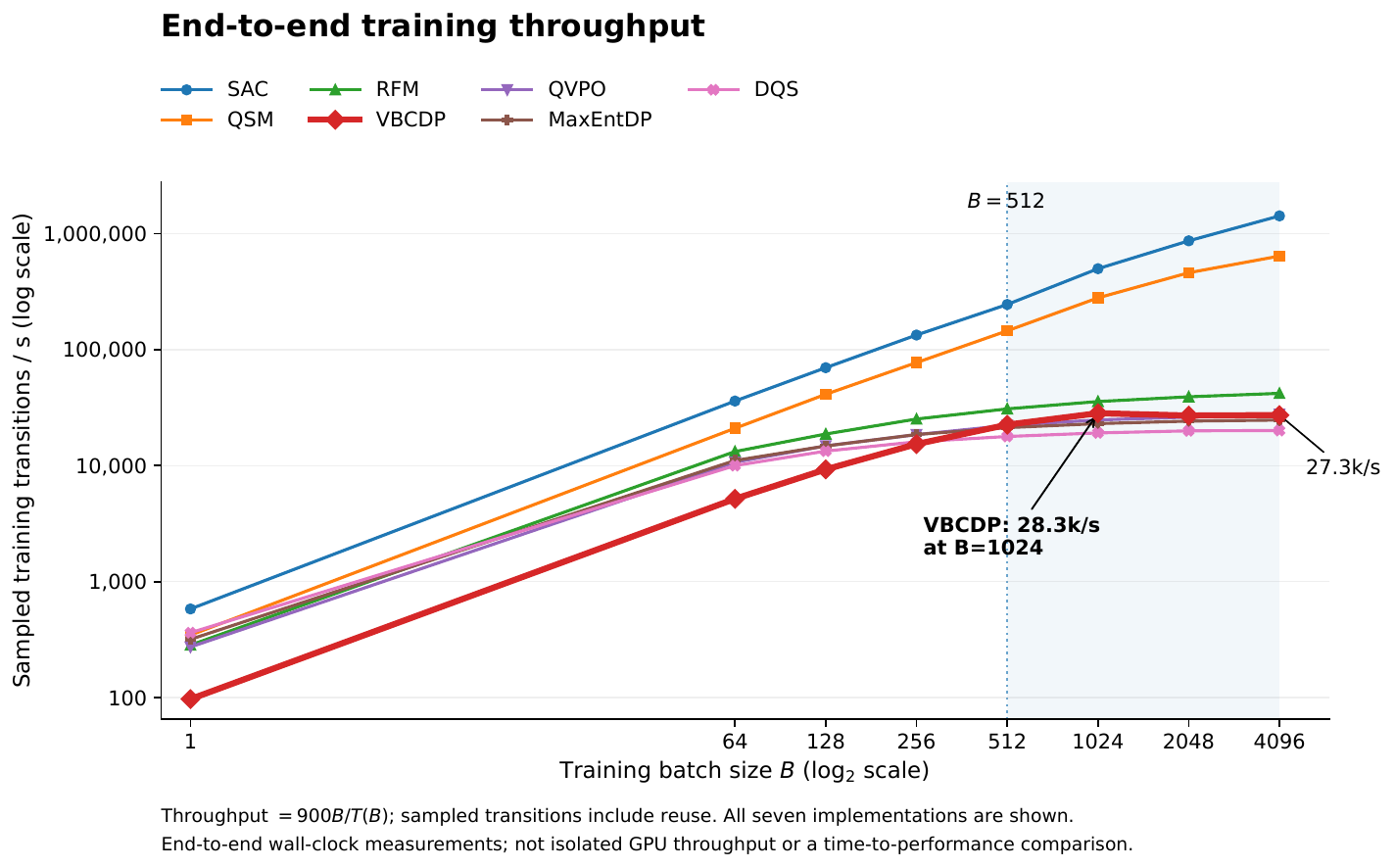}
  \caption{End-to-end sampled-transition throughput on Walker Walk.
  Throughput is $H_m(B)=900B/T_m(B)$, counting sampled training
  transitions with reuse; higher is better.
  Both axes use logarithmic scales.
  VBCDP's throughput increases to approximately
  $28.3\times10^3$ transitions/s at $B=1024$ and remains near
  $27\times10^3$ transitions/s at $B=2048$ and $4096$.
  Together with Figure~\ref{fig:efficiency-batch-speedup}, this
  separates the relative training-time crossover at $B=512$
  from the subsequent throughput plateau.}
  \label{fig:efficiency-batch-throughput}
\end{figure*}

\paragraph{Measurements.}
Let $T_m(B)$ denote the end-to-end training time of method $m$ at
batch size $B$. This wall-clock measurement covers environment
interaction, replay sampling, updates, and in-loop bookkeeping,
excluding evaluation and initialization warm-up.
We visualize these measurements through two complementary quantities.
Figure~\ref{fig:efficiency-batch-speedup} reports VBCDP's relative
training speedup,
\[
  S_m(B)=\frac{T_m(B)}{T_{\mathrm{VBCDP}}(B)},
\]
where values above one indicate shorter VBCDP training time.
Figure~\ref{fig:efficiency-batch-throughput} reports each method's
sampled-transition throughput,
\[
  H_m(B)=\frac{900B}{T_m(B)},
\]
measured in sampled training transitions per second, including reuse.
At a fixed batch size, the relative speedup also equals the
throughput ratio:
$S_m(B)=H_{\mathrm{VBCDP}}(B)/H_m(B)$.

Table~\ref{tab:efficiency-batch-inference} reports deterministic
single-observation inference latency at the final checkpoint,
with separate warm-up, synchronization, and averaging over ten calls.
Throughout the sweep, $B$ denotes the \emph{training} batch size;
inference always uses one observation.
Table~\ref{tab:efficiency-batch-q-work} reports cumulative scalar-$Q$
evaluations and action-gradient evaluations during training, both in
millions. These logical evaluation counts account for critic heads,
particles, and candidates.

\paragraph{Relative training efficiency.}
Figure~\ref{fig:efficiency-batch-speedup} reveals a batch-dependent
crossover: VBCDP trains faster than DQS and MaxEntDP at every tested
batch size $B\geq512$.
At $B=1024$, its speedups reach $1.48\times$ over DQS and
$1.23\times$ over MaxEntDP; at $B=4096$, these advantages remain
$1.36\times$ and $1.10\times$, respectively.
VBCDP also has shorter measured training time than QVPO at
$B\in\{512,1024,2048\}$, reaching a $1.14\times$ speedup at
$B=1024$, while QVPO is slightly faster at $B=4096$.
The smaller QVPO differences at $B=512$, $2048$, and $4096$
provide only tentative ordering under single-run timing.

The crossover is comparator dependent.
SAC, QSM, and RFM remain faster than VBCDP throughout the sweep,
and VBCDP has the highest training time among the seven
implementations at $B\leq256$.
Thus, the relative-speedup curves identify the batch regime in which
VBCDP gains a training-time advantage over DQS and MaxEntDP.

\paragraph{Batch amortization and throughput.}
Figure~\ref{fig:efficiency-batch-throughput} places this crossover
in context by showing absolute sampled-transition throughput.
VBCDP's throughput increases from
$5.17\times10^3$ transitions/s at $B=64$ to
$22.53\times10^3$ at $B=512$ and
$28.31\times10^3$ at $B=1024$.
Over $B=64$ to $1024$, a $16\times$ increase in batch size raises
training time from 11.135 to 32.555\,s, only $2.92\times$,
yielding a $5.47\times$ throughput increase.
This sublinear time growth is consistent with amortization of
batch-independent execution costs through parallel batch processing.

At larger batches, VBCDP's throughput approaches a plateau:
$27.03\times10^3$ transitions/s at $B=2048$ and
$27.28\times10^3$ at $B=4096$.
Correspondingly, doubling $B$ from 2048 to 4096 raises training time
from 68.200 to 135.150\,s, approximately $1.98\times$.
Together, the two figures distinguish progressive batch amortization
from the observed relative-cost crossover at $B=512$:
batching benefits are already present at smaller sizes, become
sufficient to outperform DQS and MaxEntDP at $B=512$, and yield
limited additional throughput gains beyond approximately $B=1024$.

\begin{table*}[t]
  \centering
  \caption{Deterministic single-observation inference latency
  on Walker Walk, in milliseconds.
  $B$ denotes the batch size used during training; inference always
  uses one observation.
  Measurements are taken at the final checkpoint after separate
  warm-up and synchronization, and averaged over ten calls.
  Lower is better.}
  \label{tab:efficiency-batch-inference}
  \scriptsize
  \setlength{\tabcolsep}{4pt}
  \begin{tabular}{@{}rrrrrrrr@{}}
    \toprule
    Training $B$ & SAC & QSM & RFM & \textbf{VBCDP} & QVPO & MaxEntDP & DQS \\
    \midrule
    1    & 0.367 & 0.625 & 0.666 & 0.445 & 2.461 & 0.919 & 0.976 \\
    64   & 0.361 & 0.622 & 0.654 & 0.425 & 2.241 & 0.908 & 1.053 \\
    128  & 0.310 & 0.663 & 0.682 & 0.425 & 2.391 & 0.866 & 1.009 \\
    256  & 0.328 & 0.664 & 0.651 & 0.427 & 2.498 & 0.827 & 1.138 \\
    512  & 0.406 & 0.666 & 0.742 & 0.433 & 2.378 & 0.856 & 1.070 \\
    1024 & 0.373 & 0.644 & 0.627 & 0.424 & 2.255 & 0.905 & 1.036 \\
    2048 & 0.381 & 0.643 & 0.604 & 0.454 & 2.353 & 0.919 & 1.023 \\
    4096 & 0.352 & 0.634 & 0.708 & 0.428 & 2.390 & 0.856 & 1.002 \\
    \bottomrule
  \end{tabular}
\end{table*}

\begin{table*}[t]
  \centering
  \caption{Cumulative critic workload during Walker Walk training
  with 1,000 environment steps and 900 updates:
  logical scalar-$Q$ evaluations (top) and action-gradient
  evaluations (bottom), both in millions ($10^6$).
  Counts account for critic heads, particles, and candidates.
  Zero entries indicate that the corresponding configuration uses
  no critic action-gradient evaluations.}
  \label{tab:efficiency-batch-q-work}
  \scriptsize
  \setlength{\tabcolsep}{4pt}
  \begin{tabular}{@{}rrrrrrrr@{}}
    \toprule
    \multicolumn{8}{c}{\textit{Scalar-$Q$ evaluations ($10^6$)}} \\
    \midrule
    Training $B$ & SAC & QSM & RFM & \textbf{VBCDP} & QVPO & MaxEntDP & DQS \\
    \midrule
    1    & 0.0054  & 0.0054  & 0.3564    & 0.0090  & 0.1332   & 0.9036    & 1.8036    \\
    64   & 0.3456  & 0.3456  & 19.1808   & 0.5760  & 8.0712   & 57.8304   & 115.4304  \\
    128  & 0.6912  & 0.6912  & 38.3040   & 1.1520  & 16.1352  & 115.6608  & 230.8608  \\
    256  & 1.3824  & 1.3824  & 76.5504   & 2.3040  & 32.2632  & 231.3216  & 461.7216  \\
    512  & 2.7648  & 2.7648  & 153.0432  & 4.6080  & 64.5192  & 462.6432  & 923.4432  \\
    1024 & 5.5296  & 5.5296  & 306.0288  & 9.2160  & 129.0312 & 925.2864  & 1846.8864 \\
    2048 & 11.0592 & 11.0592 & 612.0000  & 18.4320 & 258.0552 & 1850.5728 & 3693.7728 \\
    4096 & 22.1184 & 22.1184 & 1223.9424 & 36.8640 & 516.1032 & 3701.1456 & 7387.5456 \\
    \midrule
    \multicolumn{8}{c}{\textit{$\nabla_a Q$ evaluations ($10^6$)}} \\
    \midrule
    Training $B$ & SAC & QSM & RFM & \textbf{VBCDP} & QVPO & MaxEntDP & DQS \\
    \midrule
    1    & 0.0018 & 0.0018 & 0.0900   & 0.0000 & 0.0000 & 0.0000 & 0.9000    \\
    64   & 0.1152 & 0.1152 & 5.7600   & 0.0000 & 0.0000 & 0.0000 & 57.6000   \\
    128  & 0.2304 & 0.2304 & 11.5200  & 0.0000 & 0.0000 & 0.0000 & 115.2000  \\
    256  & 0.4608 & 0.4608 & 23.0400  & 0.0000 & 0.0000 & 0.0000 & 230.4000  \\
    512  & 0.9216 & 0.9216 & 46.0800  & 0.0000 & 0.0000 & 0.0000 & 460.8000  \\
    1024 & 1.8432 & 1.8432 & 92.1600  & 0.0000 & 0.0000 & 0.0000 & 921.6000  \\
    2048 & 3.6864 & 3.6864 & 184.3200 & 0.0000 & 0.0000 & 0.0000 & 1843.2000 \\
    4096 & 7.3728 & 7.3728 & 368.6400 & 0.0000 & 0.0000 & 0.0000 & 3686.4000 \\
    \bottomrule
  \end{tabular}
\end{table*}

\paragraph{Critic workload versus elapsed time.}
Table~\ref{tab:efficiency-batch-q-work} shows that VBCDP records zero
critic action-gradient evaluations across all batch sizes.
At $B=2048$, the scalar-$Q$ evaluation counts of RFM, QVPO,
MaxEntDP, and DQS are $33.2\times$, $14.0\times$, $100.4\times$,
and $200.4\times$ that of VBCDP, respectively.
The evaluated QVPO and MaxEntDP configurations also record zero
action-gradient evaluations, while SAC and QSM use fewer
scalar-$Q$ evaluations than VBCDP.

These counters quantify the critic component of training cost,
whereas Figures~\ref{fig:efficiency-batch-speedup}
and~\ref{fig:efficiency-batch-throughput} capture the full
end-to-end computation.
VBCDP additionally evaluates its value and control networks and
performs sequential diffusion/BSDE operations.
Consequently, its lower critic workload can coexist with longer
total training time, particularly at small batches.
The available BSDE timer covers the fused critic--BSDE update,
providing joint timing for the critic update and BSDE solve.

\paragraph{Inference latency.}
Table~\ref{tab:efficiency-batch-inference} shows that VBCDP's
single-observation latency remains within 0.424--0.454\,ms,
ranking second only to SAC at every setting.
This stability is consistent with the unchanged deployment
computation across training batch sizes.
QVPO has the highest inference latency, at 2.241--2.498\,ms.

Overall, the sweep characterizes end-to-end computational efficiency
at fixed interaction and update budgets.
VBCDP combines low critic workload and fast single-observation
inference with training costs that benefit from batch amortization.
Among the tested configurations, these batching gains yield shorter
training time than DQS and MaxEntDP from $B=512$ onward, while
sampled-transition throughput levels off beyond approximately $B=1024$.

\FloatBarrier
\subsection[Actor objective ablation]{Actor objective ablation}
\label{app:actor-objective-ablation}

VBCDP and Direct Path Control share the same 20k-transition offline replay
subset, frozen reference, and actor/critic/value parameter initialization.
Both use batch size 128, equal offline/online replay fractions, the same critic/value
updates and reference-coupling penalty, and 250k online interactions.
Direct Path Control replaces the centered BSDE terminal-residual objective with
expected critic value minus a finite-chain path-KL penalty, differentiated through
the sampled action paths.

VBCDP achieves higher final stochastic returns than Direct Path Control on all
six tasks (Table~\ref{tab:actor-objective-ablation}). It also has higher
learning-curve AUC on all six tasks, computed
by trapezoidal integration of the 5k-interval evaluation means and divided by 250k.
This comparison isolates the actor objective under shared parameter initialization.

\begin{table}[htbp]
  \centering
  \caption{Actor objective ablation at 250k online interactions. Each method
  was trained once per task. Each entry averages 25 stochastic evaluation
  episodes at the final checkpoint.}
  \label{tab:actor-objective-ablation}
  \small
  \begin{tabular}{lrr}
    \toprule
    Task & VBCDP & Direct Path Control \\
    \midrule
    Cartpole Swingup & 842.92 & 808.97 \\
    Finger Spin & 873.60 & 782.20 \\
    Finger Turn Hard & 770.44 & 647.48 \\
    Fish Swim & 410.52 & 386.78 \\
    Fish Upright & 896.65 & 879.67 \\
    Walker Walk & 908.84 & 865.66 \\
    \bottomrule
  \end{tabular}
\end{table}
\FloatBarrier

\subsection[Soft-value accuracy and solver resolution]{Soft-value accuracy and solver resolution}
\label{app:solver-accuracy}

We distinguish finite-sample error in the soft-value target, endpoint
discrepancy from the numerical Gibbs target, and online return sensitivity.
Here \mbox{$K$} is the number of reference paths per state and \mbox{$N$} is the
number of Euler steps.

\paragraph[Soft-value sampling error.]{Soft-value sampling error.}
We freeze the target critic and reference at 25k, 125k, and 250k interactions
on all six tasks. Each checkpoint uses 64 fixed states: 32 from fresh evaluation
trajectories and 32 from offline rows excluded from the recorded replay and
pretraining arrays. For each \mbox{$K\in\{4,8,16,32,64,128,256\}$}, we use 128
repeated antithetic path banks. The numerical benchmark uses four independent
repetitions of 65,536- and 131,072-path estimates on the native Euler grid.
Errors are measured in reward units, \mbox{$\beta Y_0$}.

Across the 18 task/checkpoint cases, the absolute mean bias at native
\mbox{$K$} is at most 0.0364.
The measured mean bias is negative in all 18 cases, consistent with
Jensen's inequality.
Increasing \mbox{$K$} to 256 reduces RMSE by
4.13--5.89 times. The benchmark's RMS change on doubling its path count ranges
from 0.0000695 to 0.00159. Table~\ref{tab:soft-value-path-count} fixes the final
critics from the native 250k runs and varies only diagnostic \mbox{$K$}, separating
sampling error from changes caused by retraining.

\paragraph[Gibbs endpoint agreement.]{Gibbs endpoint agreement.}
At the final checkpoints, we compare the frozen reference and learned policy
with the Gibbs tilt of the same reference on its native Euler grid.
For each of 64 fixed states, the target is represented by 65,536 reference endpoints
weighted by \mbox{$\exp(Q/\beta)$}; each policy supplies 4,096 stochastic endpoints.
We compute action-space weighted sliced \mbox{$W_2$} using 64 shared projections
and 2,048 quantiles, then average over states.
Table~\ref{tab:gibbs-endpoint-agreement} shows lower discrepancy on all six task
means, with a marginal reduction on Walker Walk. These distances assess the
implemented finite-grid Gibbs law.

\begin{table}[htbp]
  \centering
  \caption{Weighted sliced \mbox{$W_2$} to the native-grid Gibbs target
  (lower is better).}
  \label{tab:gibbs-endpoint-agreement}
  \small
  \begin{tabular}{lrr}
    \toprule
    Task & Frozen reference & VBCDP \\
    \midrule
    Cartpole Swingup & 0.0269 & 0.0102 \\
    Finger Spin & 0.213 & 0.0894 \\
    Finger Turn Hard & 0.316 & 0.199 \\
    Fish Swim & 0.203 & 0.150 \\
    Fish Upright & 0.157 & 0.111 \\
    Walker Walk & 0.10143 & 0.10015 \\
    \bottomrule
  \end{tabular}
\end{table}

\paragraph[Online sensitivity to path count and Euler resolution.]{Online sensitivity to path count and Euler resolution.}
We train each configuration in Table~\ref{tab:solver-resolution-return} for
250k interactions using the replay and evaluation protocol of
Appendix~\ref{app:actor-objective-ablation}. Native settings are \mbox{$K=8,N=10$}
for Finger Spin and \mbox{$K=8,N=5$} for Walker Walk.
Elapsed time on A100 GPUs includes run-specific preparation, training, and evaluation;
shared reference construction is excluded.

Table~\ref{tab:solver-resolution-return} also reports value errors for
the path-count sweep. Each row uses its own final frozen critic and a high-sample
soft-value estimate, whereas Table~\ref{tab:soft-value-path-count} keeps the critic
fixed across path counts. MC RMSE evaluates the log-moment estimator at the
training \mbox{$K$}; continuation RMSE evaluates the exponential-moving-average
value network used in critic backups. Both errors are in reward units.
Dashes indicate errors not measured for the Euler-step sweep.

\begin{table}[htbp]
  \centering
  \caption{Path-count and Euler-step sensitivity at 250k online interactions.}
  \label{tab:solver-resolution-return}
  \small
  \setlength{\tabcolsep}{4pt}
  \begin{tabular}{@{}lrrrrrr@{}}
    \toprule
    Task & \mbox{$K$} & \mbox{$N$} & MC RMSE & \shortstack{Continuation\\RMSE} & Stochastic return & Elapsed min \\
    \midrule
    Finger Spin & 8 & 10 & 0.0303 & 0.224 & 873.60 & 62.9 \\
     & 32 & 10 & 0.0163 & 0.365 & 871.40 & 74.9 \\
     & 128 & 10 & 0.0097 & 0.218 & 877.84 & 116.1 \\
     & 8 & 20 & --- & --- & 874.04 & 79.4 \\
     & 8 & 40 & --- & --- & 863.56 & 107.2 \\
    \midrule
    Walker Walk & 8 & 5 & 0.0668 & 0.466 & 908.84 & 87.6 \\
     & 32 & 5 & 0.0265 & 0.321 & 900.10 & 84.4 \\
     & 128 & 5 & 0.0185 & 0.444 & 913.52 & 110.3 \\
     & 8 & 10 & --- & --- & 901.88 & 89.6 \\
     & 8 & 20 & --- & --- & 896.69 & 124.4 \\
    \bottomrule
  \end{tabular}
\end{table}

Native stochastic returns are within 0.5\% and 0.6\% of the best tested
settings on Finger Spin and Walker Walk, respectively. Increasing \mbox{$K$} or
\mbox{$N$} does not consistently improve return, while higher resolutions can
increase elapsed time. Changing \mbox{$N$} also changes the numerical reference
and its Gibbs target, so this sweep measures practical return and cost sensitivity.
Although larger \mbox{$K$} reduces MC error, continuation error and
final return do not improve monotonically.

\paragraph[Controlled discretization check.]{Controlled discretization check.}
To examine path-law approximation separately, we also vary Euler
resolution in the quadratic and bimodal problems of
Section~\ref{sec:experiment-theory-verification}. With \mbox{$K=32$}, 6,000
training updates, and 65,536 evaluation paths per configuration, increasing
\mbox{$N$} from 5 to 80 reduces path KL from 0.119 to 0.00611 in the quadratic
case and from 1.59 to 0.0495 in the bimodal case. Finer resolution thus reduces
path-law error in these controlled problems.
\FloatBarrier

\subsection[Offline data and preparation]{Offline data and preparation}
\label{app:offline-preparation}

Each task uses 20k replay transitions selected from a 50k-transition
collection generated by a saved RFM teacher. The recorded teacher checkpoint
is at 250k training steps. For five tasks, reference preparation uses a
20k-state teacher-action bank and a further 20k-state dataset-aggregation
(DAgger) bank, each with 16 labels per state. Fish Swim uses two labels per
state and three additional 20k-entry banks: two DAgger rounds and one bank
selected from 50 episodes to include failure states. These are saved-entry
counts; states can recur across banks.

\begin{table}[htbp]
  \centering
  \caption{Epochs recorded for reference fitting.}
  \label{tab:reference-preparation}
  \small
  \begin{tabular}{lrr}
    \toprule
    Task & DDPM epochs & Bridge epochs \\
    \midrule
    Cartpole Swingup & 358 & 31 \\
    Finger Spin & 400 & 20 \\
    Finger Turn Hard & 400 & 177 \\
    Fish Swim & 400 & 172 \\
    Fish Upright & 400 & 154 \\
    Walker Walk & 400 & 30 \\
    \bottomrule
  \end{tabular}
\end{table}

Table~\ref{tab:reference-preparation} records the retained source fits.
Fish Swim's bridge preparation includes two DAgger refitting rounds with a
400-epoch limit per round, followed by 21 final fine-tuning epochs.
Table~\ref{tab:task-profiles} records the 10k--30k offline solver updates.
All preparation precedes the 250k online interactions. The controlled actor
comparison in Appendix~\ref{app:actor-objective-ablation} shares this preparation
and parameter initialization.
\FloatBarrier

\section{Qualitative Evaluation on MicroDuck}
\label{app:qualitative-microduck}

\begin{figure}[ht!]
  \centering
  \includegraphics[width=\linewidth]{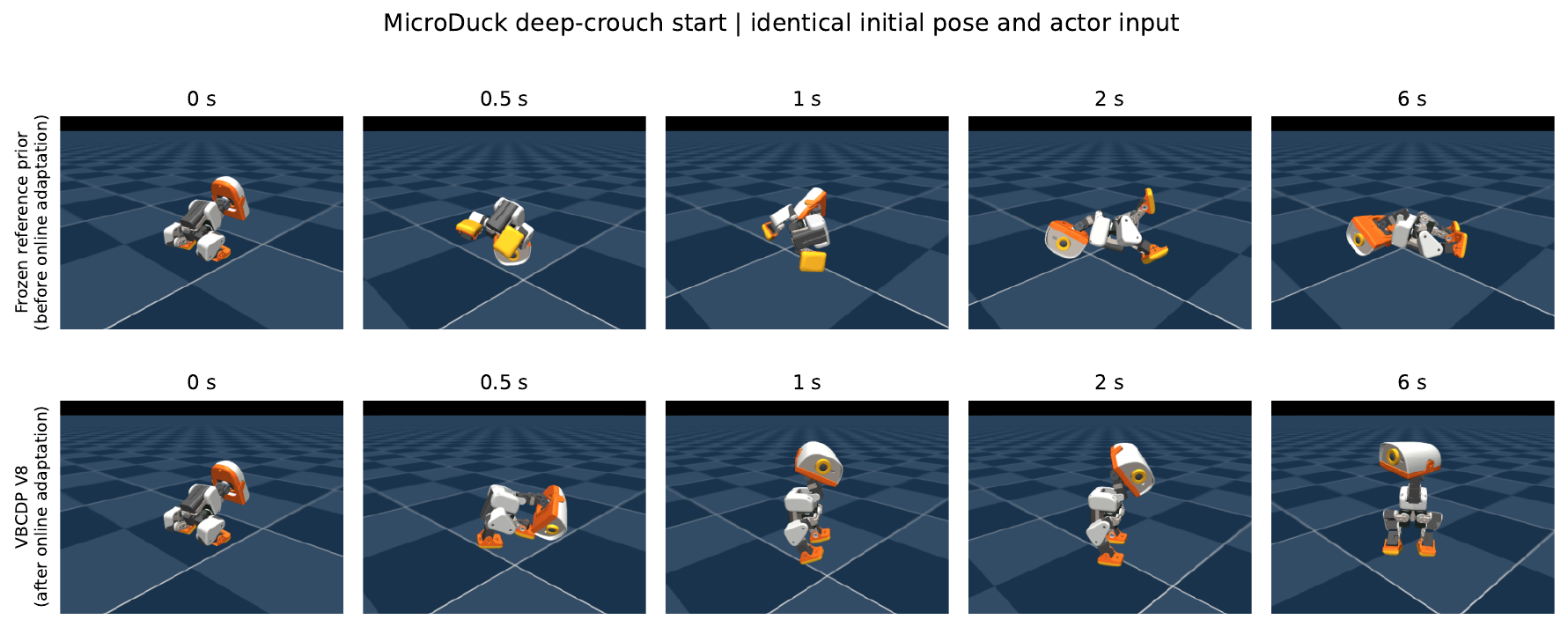}
  \caption{Qualitative recovery from the same deep-crouch initial state.
  The frozen reference policy (top) fails to convert its generated limb
  motions into an upright recovery, whereas the adapted VBCDP policy
  (bottom) produces a coordinated recovery sequence: it repositions the
  limbs, lifts the body into the upright region, and stabilizes the standing
  configuration.}
  \label{fig:microduck-v8-prior-adapted}
\end{figure}

Figure~\ref{fig:microduck-v8-prior-adapted} compares the frozen reference
policy and the adapted VBCDP policy from the same challenging deep-crouch
initial state. The two policies exhibit qualitatively different recovery
behavior. The reference policy generates local limb motions but fails to
produce a coordinated transition toward an upright configuration before the
episode terminates. In contrast, the adapted policy first reorganizes the
supporting limbs, raises the body, and then settles into a stable standing
configuration. It reaches the upright region after \(0.52\,\mathrm{s}\) and
satisfies the stable-standing criterion after \(1.10\,\mathrm{s}\), remaining
stable thereafter.

The comparison highlights a behavioral effect of online adaptation that is
not apparent from return alone. VBCDP does not merely improve the final
configuration; it changes the temporal organization of the generated action
sequence so that intermediate motions collectively drive the system out of a
difficult crouched state. This is consistent with the role of the learned
BSDE control as a trajectory-level correction to the reference generative
policy: the adapted policy retains the reference action prior while reshaping
its generated trajectory toward higher-value terminal behavior.

This example is intended as a qualitative illustration. Nevertheless, the same
recovery pattern is representative of the adapted policy's behavior on the
deep-crouch cohort, where \(63/64\) evaluated starts reached stable standing.

\end{document}